\documentclass[sigconf,nonacm]{acmart}
\usepackage{pvldb}

\usepackage{algorithm}
\usepackage{algpseudocode}
\usepackage{booktabs}
\usepackage{tabularx}
\usepackage{multirow}
\usepackage{colortbl}
\usepackage{xcolor}
\usepackage{balance}

\definecolor{ciseflag}{HTML}{F6EFF8}
\definecolor{cisezebra}{HTML}{F8FAFC}
\definecolor{ciseaccent}{HTML}{8A308C}

\newtheorem{definition}{Definition}
\newtheorem{theorem}{Theorem}
\newtheorem{proposition}{Proposition}
\newtheorem{example}{Example}

\newcommand{\R}{\mathbb{R}}
\newcolumntype{Y}{>{\raggedleft\arraybackslash}X}

\begin{document}

\title{CISE: Time Series Anomaly Detection as Constrained Initial State Estimation}

\author{Demao Zhao}
\affiliation{%
  \institution{School of Computer Science and Artificial Intelligence, Zhengzhou University}
  \city{Zhengzhou}
  \country{China}
}

\renewcommand{\shortauthors}{Demao Zhao}

\begin{abstract}
A central problem in time series anomaly detection is how to define an anomaly. Existing methods typically define anomalies as deviations from normal behavioral patterns via trajectory distances, prediction errors, or reconstruction errors; however, normal trajectories often differ substantially across runs, whereas anomalous trajectories may still incur small reconstruction errors. We observe that trajectories of the same system under varying initial states and operating regimes differ in waveform yet obey shared dynamical laws. Based on this observation, we propose CISE (Constrained Initial State Estimation), an unsupervised anomaly detection method that tests whether a single initial state satisfying normal state constraints can simultaneously explain an entire observation window under shared dynamics. Geometrically, we orthogonally decompose the trajectory fitting residual into exterior and interior subspace components measuring departures from shared dynamics and violations of normal state constraints. Local affine approximation of the normal state manifold from finite historical observations reduces estimation to closed-form ridge regression on a CPU without model pretraining or gradient iterations. Under a unified trajectory representation, CISE supports both offline anomaly localization and online detection, achieving strong accuracy and cross-entity generalization across 350 univariate and 180 multivariate time series in TSB-AD.
\end{abstract}

\maketitle
\pagestyle{plain}

\section{Introduction}
\label{sec:intro}

\begin{figure}[t]
  \centering
  \includegraphics[width=\columnwidth]{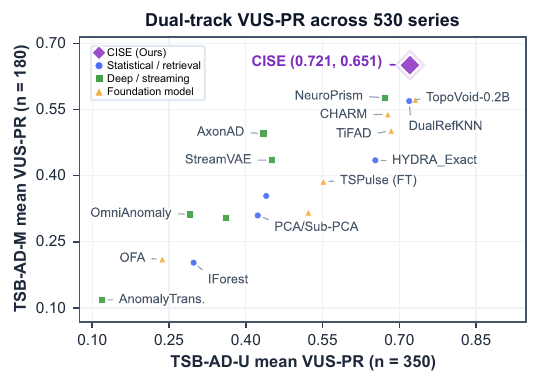}
  \caption{Dual-track VUS-PR across 530 series in TSB-AD for CISE and representative dual-track baselines (350 univariate vs.\ 180 multivariate). Running entirely on a CPU without pretraining or gradient updates, CISE reaches $(0.721, 0.651)$ and achieves the highest dual-track mean VUS-PR ($0.6856$).}
  \Description{Two-dimensional scatter plot of univariate versus multivariate mean VUS-PR across 530 TSB-AD time series, showing statistical/retrieval, deep/streaming, and foundation detectors, with CISE positioned cleanly above all baseline families at (0.7207, 0.6506).}
  \label{fig:intro_dualtrack}
\end{figure}

Time series anomaly detection aims to identify data segments that depart from normal system behavior, serving as a core operator in server cluster observability~\cite{su2019omnianomaly,tuli2022tranad}, spacecraft and industrial equipment monitoring~\cite{hundman2018detecting,katser2020skab}, and multi-domain sensor analytics~\cite{paparrizos2022tsb}. Operational data management pipelines rarely provide anomaly labels and must handle both archived historical recordings and continuously arriving telemetry streams. Practical unsupervised detectors therefore need to support both retrospective \emph{offline anomaly localization}~\cite{liu2024elephant} and real-time \emph{online anomaly detection}~\cite{boniol2021sand,lu2022damp}, while generalizing across multiple entities under a tight computational budget~\cite{jacob2025divad}.

A fundamental question in time series anomaly detection is how to define an anomaly. Existing methods typically characterize anomalies as deviations of observed sequences from learned normal patterns, measuring such deviations via subsequence trajectory distances~\cite{yeh2016matrix,yeh2024mmpad}, context-conditioned prediction errors~\cite{hundman2018detecting}, or low-dimensional reconstruction errors~\cite{su2019omnianomaly,audibert2020usad}. In real systems, however, normal trajectories often differ markedly from one another, while anomalous trajectories can yield deceptively small prediction or reconstruction errors. On the one hand, when the same system operates from different initial states (such as distinct starting phases or amplitudes in periodic processes) or under varying operating loads~\cite{jacob2025divad}, healthy trajectories exhibit large differences in waveform and marginal distribution; because a finite historical prefix samples continuous normal behavior only at discrete points, direct subsequence distance matching penalizes valid initial states or regimes absent from the sample~\cite{boniol2021sand}. On the other hand, step-wise predictors primarily check local transitions between adjacent timestamps, whereas unconstrained window reconstructors do not require an entire reconstructed window to evolve continuously from a single valid initial state; when model capacity is high, abnormal sequences that violate cross-time evolution consistency can still be reconstructed with low error~\cite{xu2024couta,xia2026dmrad}.

We observe that although trajectories produced by the same system under different initial states and operating regimes differ in appearance, they follow the same underlying dynamical laws~\cite{brunton2016sindy,lagemann2024invariance}. Pairwise waveform differences alone are therefore insufficient to declare an anomaly. Starting from the generative conditions of normal trajectories, we propose \textbf{CISE} (\emph{Constrained Initial State Estimation}), an unsupervised anomaly detection method constrained by shared dynamics. For a given observation window, CISE tests whether there exists an initial state satisfying normal state constraints such that the trajectory rolled out from that state under the shared dynamical law simultaneously explains every observation across the window. A window is flagged as anomalous when no admissible initial state can explain the observed trajectory within tolerance.

To solve this constrained estimation problem efficiently, we combine dynamical subspace projection~\cite{ku1995dpca,chow1984analytical} with local linear manifold approximation~\cite{roweis2000lle,shibuya2014local}. Geometrically, we prove that the precision-weighted whole-window trajectory fitting residual splits orthogonally into a residual outside the dynamical subspace (\emph{Law residual}) and a residual inside the subspace (\emph{State residual}), measuring departures from the shared dynamical law and violations of normal state constraints, respectively. To address the discrete sampling of the continuous normal state manifold by finite historical data, CISE approximates the state manifold within the dynamical subspace via local affine tangent charts over $K \le 5$ nearest trajectory anchors and estimates the constrained initial state through closed-form ridge regression with distance-adaptive regularization. The entire computation runs directly on a CPU without external corpus pretraining or iterative gradient updates, supporting both offline anomaly localization and strictly causal online detection under a unified block-trajectory representation. Following recent benchmark evaluation guidelines~\cite{wu2021current,paparrizos2022volume,liu2024elephant}, we evaluate CISE on 350 univariate and 180 multivariate time series from the TSB-AD benchmark as well as multi-entity and zero-shot cross-entity transfer benchmarks, verifying its accuracy, CPU efficiency, and cross-entity generalization (Figure~\ref{fig:intro_dualtrack}).

Our main contributions are summarized as follows:
\begin{itemize}
  \item We propose CISE, an unsupervised time series anomaly detection framework that reformulates anomaly detection as constrained initial state estimation, identifying anomalies by testing whether a single initial state within normal state constraints can jointly explain an entire observation window under shared dynamics.
  \item We derive an exact geometric orthogonal decomposition of whole-window trajectory fitting residuals into a subspace-exterior Law residual and a subspace-interior State residual, separately quantifying departures from shared dynamical laws and normal state constraints, and establish the theoretical consistency cost of sharing a single initial state across time blocks.
  \item We approximate the normal state manifold from finite historical observations via local affine tangent charts, reducing constrained initial state estimation to a closed-form ridge regression problem of order at most five that runs entirely on CPU without pretraining or gradient iterations and unifies offline localization with causal online detection.
  \item Extensive experiments across 530 time series in TSB-AD, five multi-entity telemetry suites (143 series), and zero-shot cross-entity server transfer tasks demonstrate that CISE delivers strong univariate and multivariate accuracy alongside up to two orders of magnitude CPU speedup over competitive retrieval and neural baselines.
\end{itemize}

The remainder of this paper is organized as follows. Section~\ref{sec:related} reviews related work. Section~\ref{sec:method} presents the CISE methodology and its theoretical properties. Section~\ref{sec:experiments} reports experimental results and ablation analyses. Section~\ref{sec:conclusion} concludes the paper.

\section{Related Work}
\label{sec:related}

Time series anomaly detection is a foundational operator in modern data management, cloud observability, and industrial telemetry pipelines. A central design choice across existing paradigms lies in how anomalies are defined and quantified as departures from normal patterns, primarily via subspace and subsequence distances, temporal prediction errors, or representation reconstruction errors. We review three closely related research threads and clarify how CISE connects them through constrained initial state estimation.

\subsection{Statistical Geometry, Subspace Projection, and Subsequence Retrieval}
Driven by the throughput, latency, and interpretability requirements of large-scale time series management, statistical geometry and subsequence retrieval methods build analytical foundations from linear subspace projection, autoregressive recursion, and nonparametric distance distributions. Along the correlation-subspace and analytical-redundancy direction, Principal Component Analysis (PCA), Sub-PCA~\cite{paparrizos2022tsb}, and Dynamic PCA (DPCA)~\cite{ku1995dpca} project multivariate or time-lagged windows onto dominant covariance subspaces and monitor orthogonal projection residuals to capture cross-variable coupling breakdowns; parity-space theory~\cite{chow1984analytical} and local subspace classifiers~\cite{shibuya2014local} provide classical geometric tools for checking multi-step output consistency and local affine neighborhood support~\cite{qin2003monitoring,roweis2000lle}. Along parametric temporal recursion, ARIMA and Vector Autoregression (VAR) model causal linear transitions between adjacent steps and score one-step or multi-step innovations. Along nonparametric density and similarity search, Isolation Forest~\cite{liu2008isolation} measures sample isolation via random partitioning, $k$-nearest neighbors ($k$-NN) characterizes empirical historical support, and Matrix Profile~\cite{yeh2016matrix}, DAMP~\cite{lu2022damp}, SAND~\cite{boniol2021sand}, and multidimensional MMPAD~\cite{yeh2024mmpad} compute nearest-neighbor subsequence joins for discord discovery over long archives and streams.

Recent benchmark studies have systematically examined evaluation reliability in time series anomaly detection. Wu and Keogh~\cite{wu2021current} exposed label and metric biases in legacy datasets, VUS~\cite{paparrizos2022volume} and affiliation metrics~\cite{huet2022affiliation} introduced threshold-free and range-aware scoring, and the heterogeneous TSB-AD benchmark~\cite{liu2024elephant} established unified evaluation across univariate and multivariate domains. These benchmark analyses consistently show that mathematically concise subspace projection and historical neighborhood methods remain competitive in both detection accuracy and CPU efficiency without gradient training.

\subsection{Deep Representation Learning, Cross-Regime Monitoring, and Foundation Models}
To model nonlinear spatiotemporal coupling in multivariate systems, deep learning detectors have explored probabilistic reconstruction, contextual prediction, and cross-regime alignment. Donut~\cite{xu2018donut} and OmniAnomaly~\cite{su2019omnianomaly} combine variational autoencoders with stochastic recurrent networks to model seasonal and multivariate latent distributions; USAD~\cite{audibert2020usad} uses adversarial dual autoencoders to amplify subtle reconstruction discrepancies; TranAD~\cite{tuli2022tranad}, Anomaly Transformer~\cite{xu2022anomaly}, and xLSTMAD~\cite{faber2025xlstmad} employ self-attention or extended recurrent architectures to capture long-range context. Building on frequency and structural priors, TimesNet~\cite{wu2023timesnet}, FITS~\cite{xu2024fits}, and CATCH~\cite{wu2025catch} compactly represent multi-periodic waveforms via 2D period folding, frequency interpolation, and channel-aware frequency patching; SGAT-AE~\cite{zheng2024sgatae} and Moon~\cite{yao2026moon} strengthen inter-variable spatial topology and morphological extraction via self-learning graph attention or multivariate Markov transition fields; for streaming telemetry, STREAM-VAE~\cite{ozer2025streamvae} and AxonAD~\cite{ozer2026axonad} separate slow drift from fast transients via dual-path routing and predictable attention-query dynamics.

To handle training noise and distribution shifts across operating regimes and entities, COUTA~\cite{xu2024couta} calibrates one-class boundaries with uncertainty modeling, DMRAD~\cite{xia2026dmrad} combines dynamic trend--seasonal decomposition with memory-aware reconstruction to mitigate training contamination, and DACAD~\cite{darban2025dacad} and DIVAD~\cite{jacob2025divad} promote cross-regime transfer via domain-adaptive learning. Concurrently, pretrained time-series foundation models extract transferable representations from large multi-domain corpora: OFA~\cite{zhou2023ofa} and MOMENT~\cite{goswami2024moment} adapt pretrained sequence backbones to general time-series tasks, Time-RCD~\cite{lan2026timercd} learns relative context discrepancy on synthetic corpora, and TSPulse~\cite{ekambaram2025tspulse} and CHARM~\cite{dutta2026charm} introduce dual-space miniature backbones and channel-aware joint-embedding predictive architectures (JEPA) for embedding retrieval. While expressive, neural and foundation detectors generally rely on corpus pretraining or iterative GPU optimization.

\subsection{Dynamical Systems Modeling and Initial-State-Driven Trajectory Evolution}
In scientific machine learning and system identification, time series are modeled through their generative mechanisms via an initial state evolved by a dynamical operator. SINDy~\cite{brunton2016sindy} identifies sparse governing equations from data, while Koopman operator methods~\cite{lusch2018deepkoopman} lift nonlinear flows into feature spaces admitting linear multi-step algebraic evolution. Along continuous-time latent integration and segmented state estimation, Neural ODE~\cite{chen2018neuralode}, Latent ODE / ODE-RNN~\cite{rubanova2019latentode}, and $\text{ODE}^2\text{VAE}$~\cite{yildiz2019ode2vae} generate trajectories by integrating vector fields from latent initial states; multiple-shooting and variational state-estimation methods (MSVI)~\cite{ribeiro2020smoothness,hegde2022msvi} jointly estimate segment initial states under inter-segment continuity constraints to stabilize inference over oscillatory horizons, and LSD~\cite{uray2026lsd} introduces latent stochastic differential equations for irregular multivariate anomaly detection. Addressing trajectory diversity across system realizations with varying initial conditions or operating parameters, LaDID~\cite{lagemann2024invariance} decomposes trajectories into realization-specific initial-state factors and realization-invariant evolution laws for forward forecasting.

In summary, statistical geometry provides fast subspace projection, local neighborhood support, and closed-form solvers; deep learning and foundation models highlight cross-regime generalization; and dynamical systems theory reveals how diverse trajectories arise from distinct initial states evolving under shared laws. Motivated by these complementary perspectives, we revisit anomaly detection from the generative conditions of normal trajectories and formulate unsupervised detection as constrained initial state estimation (CISE).

\section{Constrained Initial State Estimation}
\label{sec:method}

Trajectories produced by the same physical or software system under different initial states and operating conditions can differ substantially in waveform and amplitude, yet they obey the same underlying dynamical laws. Building on this observation, we formulate \textbf{CISE} (\emph{Constrained Initial State Estimation}): given an observation window, rather than comparing raw waveform distances in isolation or scoring one-step prediction residuals, CISE tests whether there exists a \emph{single} initial state within the normal state constraints whose multi-step trajectory rolled out under shared dynamics simultaneously explains all observations across the window.

\begin{figure*}[t]
  \centering
  \includegraphics[width=\textwidth]{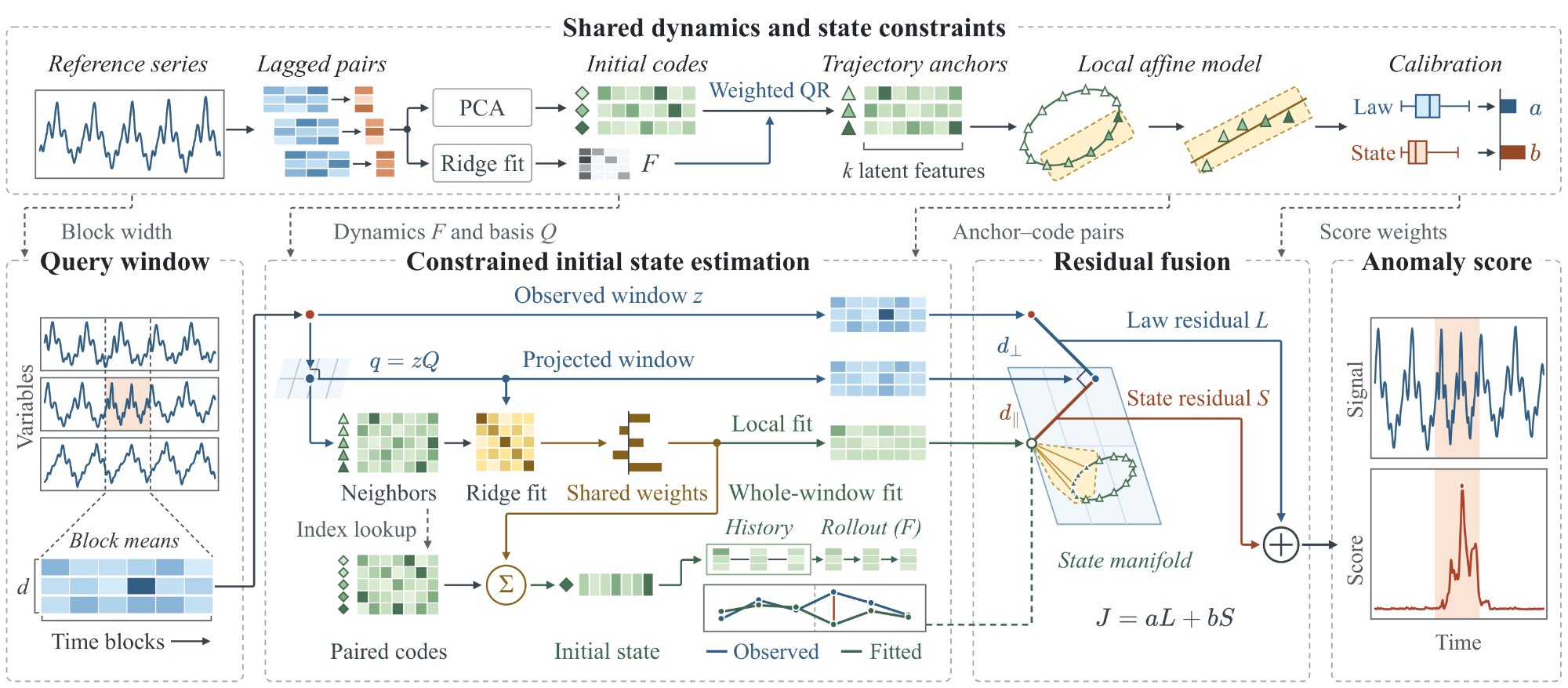}
  \caption{Overview of the CISE framework. \textbf{Top (offline modeling of shared dynamics and state constraints):} from reference series, CISE selects an adaptive block width $\Delta$, forms lagged history--successor block pairs, extracts initial codes via PCA, and fits a shared affine transition operator $F$ via ridge regression. A weighted thin QR factorization yields an orthonormal basis $Q$ for the dynamical subspace together with paired trajectory anchors, around which local affine tangent models of the normal state manifold are precomputed and residual weights $(a, b)$ are calibrated. \textbf{Bottom (query window scoring):} a query window is summarized into block means, mapped to weighted coordinates $z$, and projected orthogonally onto $q = zQ$ to isolate the subspace-exterior Law residual $L = d_\perp^2$. Solving a single closed-form ridge regression of order $K \le 5$ in the nearest anchor's tangent chart produces shared affine weights across all blocks, recovering both the constrained initial state with its whole-window rollout and the in-subspace State residual $S$, which are fused into the final anomaly score.}
  \Description{Two-tier architecture diagram of CISE showing offline shared dynamics and local affine state manifold construction on top, and query window projection, closed-form constrained initial state estimation, orthogonal residual fusion, and anomaly scoring on the bottom.}
  \label{fig:framework}
\end{figure*}

Section~\ref{sec:formulation} formalizes the detection problem, introduces the generative anomaly criterion, and outlines the workflow in Figure~\ref{fig:framework}. Section~\ref{sec:subspace} presents the unified block-mean trajectory representation, shared dynamics identification, and precision-weighted trajectory subspace. Section~\ref{sec:decomposition} proves the orthogonal decomposition of trajectory fitting residuals. Section~\ref{sec:affine} details the local affine manifold approximation, closed-form ridge estimator, and theoretical guarantees. Section~\ref{sec:scoring} describes quantile calibration, unified offline and causal online scoring, and computational complexity.

\subsection{Problem Formulation and Overview}
\label{sec:formulation}

To match row-major time-series storage, unless stated otherwise, per-timestamp observations, window trajectories, subspace coordinates, latent state codes, and neighborhood affine weights are written as \emph{row vectors} (identifying $\R^{1 \times m}$ with $\R^m$); local ridge coefficients $\alpha \in \R^{K \times 1}$, the all-ones vector $\mathbf{1}_K \in \R^{K \times 1}$, and the first standard basis vector $\mathbf{e}_1 \in \R^{K \times 1}$ are column vectors.

\begin{definition}[Unsupervised Time Series Anomaly Detection]
\label{def:tsad}
Let $\mathcal{R} = \{X^{(r)}\}_{r=1}^N$ be an unlabeled reference set of $N$ predominantly normal time series, where $X^{(r)} \in \R^{T_r \times C}$ has $C$ channels ($C = 1$ for univariate and $C > 1$ for multivariate series). Given a target series $X = (x_1, \dots, x_T)^\top \in \R^{T \times C}$, the goal is to assign a continuous anomaly score $s(t) \in \R_{\ge 0}$ to each timestamp $t \in \{1, \dots, T\}$ without anomaly labels, where larger values indicate greater departure from normal system behavior.
\end{definition}

Definition~\ref{def:tsad} covers two deployment axes under a common formulation. Regarding reference data, it supports both the single-series regime ($N = 1$), where a normal prefix of the target series serves as the reference, and the multi-entity or zero-shot cross-entity regime ($N > 1$), where shared laws are learned from multiple source instances and applied directly to unseen target instances. Regarding temporal causality, it supports both \emph{offline anomaly localization} over an archived sequence $X_{1:T}$ and \emph{causal online anomaly detection}, where $s(t)$ depends strictly on the prefix $X_{1:t}$ available up to time $t$.

How an anomaly is defined determines the decision boundary of an unsupervised detector. The following example illustrates why piecewise reconstruction error and one-step prediction error can each miss structural anomalies.

\begin{example}[Distinguishing Dynamical and State-Constraint Violations]
\label{ex:oscillator}
Consider a second-order periodic system governed by $x_{\tau+2} = -x_\tau$. Starting from any two-dimensional initial state $s = (u, v)$, a 4-step trajectory takes the form $g(u, v) = (u, v, -u, -v)$; suppose normal operation restricts initial states to the unit disk $\mathcal{M} = \{(u, v) \in \R^2 : u^2 + v^2 \le 1\}$. Examine two anomalous windows whose pointwise magnitudes appear benign:
(i) \emph{Cross-time inconsistent window} $w_A = (1, 0, 0, -1)$: its first half $(1, 0)$ matches the normal trajectory $g(1, 0)$ and its second half $(0, -1)$ matches $g(0, 1)$, so piecewise reconstruction errors vanish; yet the continuation uniquely determined by $(1, 0)$ is $(-1, 0)$, so no \emph{single} initial state generates the entire window $w_A$.
(ii) \emph{State-constraint violating window} $w_B = (1, 1, -1, -1)$: it satisfies every step of the recurrence with zero local prediction error, yet its unique initial state $(1, 1)$ has $u^2 + v^2 = 2 > 1$ outside $\mathcal{M}$ (similarly, if $\mathcal{M}$ is the unit circle $u^2 + v^2 = 1$, the stalled trajectory $(0, 0, 0, 0)$ obeys the recurrence but falls into the interior cavity of $\mathcal{M}$).
\end{example}

Example~\ref{ex:oscillator} motivates two necessary and sufficient generative conditions for a normal window: the entire window must evolve continuously under the shared dynamical law, and its generating initial state must lie on the normal state manifold.

\begin{definition}[Constrained Initial State Trajectory Discrepancy]
\label{def:cise_dist}
Let $w \in \R^m$ be the unified trajectory representation of an observation window, $g_F(s) \in \R^m$ be the whole-window trajectory rolled out from initial state $s \in \R^k$ under a shared dynamical operator $F$, $\mathcal{M} \subset \R^k$ be a nonempty normal initial-state manifold, and $\mathcal{W} \in \R^{m \times m}$ be an invertible linear precision metric estimated from $\mathcal{R}$. The ideal trajectory discrepancy of $w$ is the weighted squared distance from $w$ to the set of reachable normal trajectories:
\begin{equation}
  \mathcal{D}(w) = \inf_{s \in \mathcal{M}} \|(w - g_F(s))\mathcal{W}\|_2^2 .
  \label{eq:ideal_dist}
\end{equation}
\end{definition}

When $\mathcal{M}$ is closed in $\R^k$, the weighted reachable set is closed and nonempty in $\R^m$, so $\mathcal{D}(w) \le \varepsilon^2$ holds if and only if at least one admissible initial state $s \in \mathcal{M}$ explains the entire window $w$ within tolerance $\varepsilon$.

\paragraph{Framework Overview.}
Solving Eq.~\eqref{eq:ideal_dist} directly faces two obstacles: multi-step dynamics and nonconvex manifold constraints are coupled in the window space, and finite reference series provide only discrete samples on $\mathcal{M}$. As shown in Figure~\ref{fig:framework}, CISE addresses both obstacles in two stages:
\begin{enumerate}
  \item \textbf{Offline Modeling (\textnormal{top row}, \emph{Shared dynamics and state constraints}):} CISE selects an adaptive block width $\Delta$ (\emph{Block width}), constructs lagged history--successor pairs (\emph{Lagged pairs}), extracts PCA initial codes (\emph{Initial codes}), and fits the shared transition operator $F$ via ridge regression. Applying a weighted thin QR factorization (\emph{Weighted QR}) to the open-loop rollout map produces an orthonormal subspace basis $Q$ (\emph{Dynamics $F$ and basis $Q$}) and paired trajectory anchors (\emph{Anchor--code pairs}), followed by precomputing local affine tangent models (\emph{Local affine model}) and quantile calibration weights $a, b$ (\emph{Calibration}).
  \item \textbf{Query Scoring (\textnormal{bottom row}):} Each query window is compressed into block means (\emph{Query window}), mapped to weighted coordinates $z$, and projected onto $q = zQ$, separating out the initial-state-independent \emph{Law residual} $L = d_\perp^2$. Inside the subspace, a closed-form ridge regression over $K \le 5$ neighbor anchors (\emph{Constrained initial state estimation}) yields shared affine weights across all blocks, recovering the local fit, the \emph{State residual} $S$, and the constrained initial state $\hat{s}$ with its whole-window rollout; fusing $J = aL + bS$ (\emph{Residual fusion}) produces offline or online anomaly scores.
\end{enumerate}

\subsection{Shared Dynamics Modeling and Weighted Trajectory Subspace}
\label{sec:subspace}

This subsection corresponds to the \emph{Query window} block at the bottom left of Figure~\ref{fig:framework} and the subspace construction from \emph{Reference series} to \emph{Trajectory anchors} on the top row.

\paragraph{Unified Block-Mean Trajectory Representation.}
To account for differing channel scales, transient spikes, and steady-state baseline shifts across entities using reference statistics alone, CISE transforms raw observations into $d$ active working features ($1 \le d \le C$): single-record inputs undergo reference standardization and Huber magnitude damping (with regularized covariance whitening on multi-channel active references); when $N > 1$ reference recordings are provided, a causal prefix-mean shrinkage proportional to the between-to-within recording variance ratio aligns distinct operating points to a common coordinate origin. From the autocorrelation peak and lag-one decay of the reference set, CISE selects an adaptive block width $\Delta$ (Appendix~\ref{app:impl}) to suppress high-frequency sampling noise and match the system's characteristic timescale.

Taking right-aligned causal block means of width $\Delta$ over the $d$-dimensional feature stream represents any completed window of length $W = B\Delta$ (with $B = 6$ fixed throughout) as six consecutive non-overlapping block means $u_1, u_2, \dots, u_6 \in \R^d$ ordered chronologically from oldest to newest (the $d \times 6$ \emph{Block means} array in Figure~\ref{fig:framework}). Denote the first three history blocks by $h = [u_1, u_2, u_3] \in \R^p$ ($p = 3d$), the three continuation blocks by $y = [u_4, u_5, u_6] \in \R^p$, and the full window trajectory by $w = [h, y] \in \R^m$ ($m = 6d$). This representation shares an identical algebraic structure across univariate and multivariate inputs, single-series and multi-entity settings, and offline and online inference. During offline system identification, $h$ serves as a known lagged input; at query time, the underlying initial state is unknown and is inferred jointly from all six blocks of $w$.

\paragraph{Shared Dynamics Identification and Open-Loop Rollout.}
By delay-embedding theory~\cite{takens1981detecting}, local system states can be represented by consecutive history blocks $h = [u_1, u_2, u_3]$. Offline, CISE extracts $M$ ($M \le 1024$) evenly spaced complete windows $\{w_i = [h_i, y_i]\}_{i=1}^M$ without crossing recording boundaries. Because two six-block windows shifted by one block share five identical blocks, regressing the full window directly would degenerate into copying overlapping blocks; CISE therefore regresses only the \emph{first unseen block} $u_{i,4} \in \R^d$ immediately following $h_i$ (\emph{Lagged pairs}). Let $\bar{h}, \bar{u}_4$ denote the reference means and $Z_h \in \R^{M \times p}$, $Y_4 \in \R^{M \times d}$ the centered matrices. Retaining the top $r$ ($r \ge 1$) positive eigenvalues $\Lambda_r$ and orthonormal eigenvectors $U_r \in \R^{p \times r}$ of $Z_h^\top Z_h / M$ (degenerating to $k = 0, S = 0$ if $Z_h = 0$), spectral ridge regression (\emph{Ridge fit}) yields the one-block transition matrix $A \in \R^{p \times d}$ and the augmented affine companion operator $F \in \R^{(p+1)\times(p+1)}$ advancing $[u_1, u_2, u_3]$ by one block:
\begin{equation}
  \begin{aligned}
    A &= U_r(\Lambda_r + \rho I_r)^{-1} U_r^\top Z_h^\top Y_4 / M, \\
    [h,\, 1]F &= [u_2,\, u_3,\, \bar{u}_4 + (h - \bar{h})A,\, 1] ,
  \end{aligned}
  \label{eq:transition}
\end{equation}
where $\rho > 0$ is a small trace-scaled ridge penalty. Applying $F$ three times in \emph{open loop} advances the state using its own predicted blocks without feeding back observed values from $y$. Letting $I_{\mathrm{hist}}$ extract the first $p$ history coordinates of the augmented state and $C_{\mathrm{new}}$ extract the newly predicted third block at each step, the joint rollout operator from an augmented history to all six blocks is $H_F = [I_{\mathrm{hist}}, F C_{\mathrm{new}}, F^2 C_{\mathrm{new}}, F^3 C_{\mathrm{new}}] = [H^\top, h_0^\top]^\top \in \R^{(p+1)\times m}$, with linear part $H \in \R^{p \times m}$ and intercept $h_0 \in \R^m$. Retaining the leading $k$ ($1 \le k \le \min(32, r)$) columns of $U_r$ as the column-orthonormal initial-code basis $E \in \R^{p \times k}$ (\emph{PCA}), each reference window yields an initial code $s_i = (h_i - \bar{h})E \in \R^k$ (\emph{Initial codes}). Mapping any candidate initial state $s \in \R^k$ to its history $\bar{h} + s E^\top$ and applying $H_F$ gives the whole-window trajectory generator (\emph{History} followed by \emph{Rollout ($F$)}):
\begin{equation}
  g_F(s) = c_0 + s D, \qquad c_0 = \bar{h}H + h_0, \quad D = E^\top H ,
  \label{eq:generator}
\end{equation}
where $c_0 \in \R^m$ and $D \in \R^{k \times m}$. Unlike forward-only predictors that condition on a noisy first half $h$ as ground truth, $s$ in Eq.~\eqref{eq:generator} governs both the history and rollout segments, allowing later observations in the window to constrain and refine the initial-state estimate.

\paragraph{Precision Metric and Weighted Thin QR Factorization.}
In multivariate or strongly periodic processes, normal variance along dominant oscillation modes is much larger than along weakly excited cross-channel coupling modes. CISE estimates an invertible linear precision metric $\mathcal{W} \in \R^{m \times m}$ from the full-rank reference rollout responses prior to rank-$k$ truncation (combining optional periodic block contrast with inverse-square-root spectral precision scaling beyond the leading $k$ modes; see Appendix~\ref{app:impl}), preventing weak cross-sensor coupling violations from being masked by large-amplitude oscillations.

Computing the \emph{thin QR factorization} $(D\mathcal{W})^\top = Q R$ (\emph{Weighted QR}) yields $Q \in \R^{m \times k}$ with $Q^\top Q = I_k$ and an upper-triangular matrix $R \in \R^{k \times k}$. Because the history submatrix $E^\top$ of $D$ has full row rank and $\mathcal{W}$ is invertible, $R$ is nonsingular and the columns of $Q$ span the $k$-dimensional \emph{weighted dynamical subspace} $\mathcal{S}_{\mathrm{dyn}} = \operatorname{row}(D\mathcal{W})$. For any query window $w$, its weighted observation $z \in \R^m$, projected subspace coordinates $q \in \R^k$, and the reference \emph{trajectory anchors} $c_i \in \R^k$ are given by
\begin{equation}
  z = (w - c_0)\mathcal{W}, \qquad q = z Q, \qquad c_i = s_i R^\top .
  \label{eq:projection}
\end{equation}
Offline, CISE stores the paired library $\{(c_i, s_i)\}_{i=1}^M$ (\emph{Anchor--code pairs}). Because $D\mathcal{W} = R^\top Q^\top$ and $Q^\top Q = I_k$, any two states $s, s' \in \R^k$ satisfy $\|(g_F(s) - g_F(s'))\mathcal{W}\|_2 = \|s R^\top - s' R^\top\|_2$: Euclidean distance in the $k$-dimensional anchor space equals whole-window trajectory distance in the $m$-dimensional weighted space.

\subsection{Orthogonal Geometric Decomposition of Trajectory Residuals}
\label{sec:decomposition}

With the orthonormal basis $Q$ established, we formalize the geometric link between the projection $q = zQ$ and the \emph{Residual fusion} diagram in Figure~\ref{fig:framework}.

\begin{theorem}[Orthogonal Decomposition of Whole-Window Trajectory Residuals]
\label{thm:orthogonal}
For any observation window $w \in \R^m$ and any candidate initial state $s \in \R^k$, the weighted whole-window trajectory fitting error decomposes orthogonally into an exterior residual $L = d_\perp^2$ and an interior subspace deviation $d_\parallel^2(s)$:
\begin{equation}
  \begin{aligned}
    \|(w - g_F(s))\mathcal{W}\|_2^2 &= L + d_\parallel^2(s), \\
    L = \|z - q Q^\top\|_2^2, &\quad d_\parallel^2(s) = \|q - s R^\top\|_2^2 .
  \end{aligned}
  \label{eq:orthogonal_split}
\end{equation}
\end{theorem}

\begin{proof}
By Eqs.~\eqref{eq:generator}--\eqref{eq:projection}, $(w - g_F(s))\mathcal{W} = z - s D\mathcal{W} = (z - q Q^\top) + (q - s R^\top)Q^\top$. Since $(z - q Q^\top)Q = zQ - zQ(Q^\top Q) = 0$, the two row vectors are orthogonal. Moreover, $Q^\top Q = I_k$ implies $\|(q - s R^\top)Q^\top\|_2 = \|q - s R^\top\|_2$, and the Pythagorean identity gives Eq.~\eqref{eq:orthogonal_split}.
\end{proof}

Theorem~\ref{thm:orthogonal} separates constrained trajectory matching into two complementary quantities and yields an immediate retrieval speedup:
\begin{itemize}
  \item \textbf{Law Residual ($L = d_\perp^2$):} $L$ does not depend on the candidate state $s$. It measures the vertical discrepancy outside $\mathcal{S}_{\mathrm{dyn}}$ that cannot be removed even by an unconstrained state in $\R^k$, generalizing parity-space analytical redundancy~\cite{chow1984analytical}. Because $\mathcal{S}_{\mathrm{dyn}}$ is spanned jointly by $F$ and $E$, $L$ increases sharply whenever a window violates cross-time evolution under $F$ (such as $w_A$ in Example~\ref{ex:oscillator} or an abrupt inter-sensor decoupling) or departs from the retained history subspace.
  \item \textbf{In-Subspace State Deviation ($d_\parallel^2(s)$):} Taking the infimum of Eq.~\eqref{eq:orthogonal_split} over $s \in \mathcal{M}$ decouples Eq.~\eqref{eq:ideal_dist} into $\mathcal{D}(w) = L + \inf_{s \in \mathcal{M}} d_\parallel^2(s)$. The second term acts entirely within the $k$-dimensional subspace to test whether a dynamically consistent trajectory violates normal state amplitude or phase constraints (such as $w_B$ in Example~\ref{ex:oscillator}).
  \item \textbf{Lossless $k$-Dimensional Neighbor Retrieval:} Because $L$ is constant across all anchors for a given query, ranking anchors by $\|q - c_j\|_2$ in $\R^k$ is identical to ranking full trajectories in $\R^m$, reducing per-query scan cost from $O(Mm)$ to $O(Mk)$ with $k \ll m$.
\end{itemize}

\subsection{Local Affine State Manifold Approximation and Closed-Form Estimation}
\label{sec:affine}

Theorem~\ref{thm:orthogonal} reduces state-constraint verification to measuring distance from $q \in \R^k$ to the normal manifold image in anchor coordinates. Finite reference series sample only $M$ discrete anchors $\{c_i\}_{i=1}^M$: using the nearest-anchor distance $\min_i \|q - c_i\|_2^2$ inflates residuals at unsampled intermediate phases, whereas allowing unconstrained global linear combinations spans across interior cavities of nonconvex manifolds (such as periodic rings). CISE therefore precomputes local affine tangent charts around each anchor offline (\emph{Local affine model}) and solves a distance-adaptive closed-form ridge regression at query time (\emph{Constrained initial state estimation}).

\paragraph{Offline Local Tangent Chart Precomputation.}
For each anchor $c_i$, CISE retrieves $c_i$ together with its $K - 1$ nearest anchors ($K = \min(5, M)$) and stacks them in identical order (with $c_i$ in row 1) to form the local anchor matrix $C_i \in \R^{K \times k}$ and paired code matrix $S_i \in \R^{K \times k}$ ($C_i = S_i R^\top$). Let $J_K = I_K - \mathbf{1}_K \mathbf{1}_K^\top / K$ be the centering matrix. From the eigendecomposition of the $K \times K$ Gram matrix $(J_K C_i)(J_K C_i)^\top$, let $P_i \in \R^{K \times K}$ project orthogonally onto eigenvectors whose eigenvalues are positive and at least $5\%$ of the largest eigenvalue, filtering local sampling noise. Offline, each chart stores the local tangent generator $V_i = P_i J_K C_i \in \R^{K \times k}$, tangent energy $e_i = \|V_i\|_F^2$, and the smallest positive distance $r_i$ from $c_i$ to a distinct neighbor in $C_i$ ($r_i = 0$ if all neighbors coincide).

\paragraph{Distance-Adaptive Closed-Form Ridge Regression.}
Given $q = zQ$, CISE finds the nearest anchor $i^* = \arg\min_j(\|c_j\|_2^2 - 2 q c_j^\top)$ (\emph{Neighbors}), forms the displacement $\delta = q - c_{i^*} \in \R^k$ with norm $\ell = \|\delta\|_2$, and approximates the local manifold by $c_{i^*} + \alpha^\top V_{i^*}$ ($\alpha \in \R^{K \times 1}$). Setting the relative gap ratio $\chi = \ell / r_{i^*}$ ($\chi = 0$ if $r_{i^*} = 0$), the ridge penalty $\eta$ adapts with distance to penalize far extrapolation:
\begin{equation}
  \eta = \max\!\big\{10^{-4},\; e_{i^*}\max(0.05/K,\; \chi - 1)\big\} .
  \label{eq:adaptive_eta}
\end{equation}
Minimizing $\|\delta - \alpha^\top V_{i^*}\|_2^2 + \eta\|\alpha\|_2^2$ yields the unique closed-form solution (\emph{Ridge fit}):
\begin{equation}
  \hat{\alpha} = (V_{i^*} V_{i^*}^\top + \eta I_K)^{-1} V_{i^*} \delta^\top .
  \label{eq:closed_ridge}
\end{equation}
Because $K \le 5$ and $\eta > 0$, Eq.~\eqref{eq:closed_ridge} solves a symmetric positive definite linear system of order at most $5 \times 5$ directly on CPU without gradient iterations. Mapping $\hat{\alpha}$ back to the $K$ neighbors gives the \emph{shared affine weight} vector $\beta \in \R^K$ (\emph{Shared weights}) and the estimated \emph{constrained initial state} $\hat{s} \in \R^k$ (\emph{Initial state}):
\begin{equation}
  \beta = \mathbf{e}_1^\top + \hat{\alpha}^\top P_{i^*} J_K, \qquad \hat{s} = \beta S_{i^*} .
  \label{eq:shared_weights}
\end{equation}
Because $J_K \mathbf{1}_K = 0$, the weights sum to one ($\beta \mathbf{1}_K = 1$) and satisfy $c_{i^*} + \hat{\alpha}^\top V_{i^*} = \beta C_{i^*} = \hat{s} R^\top$. As shown in the center panel of Figure~\ref{fig:framework}, the same shared weights $\beta$ yield both the in-subspace local fit $\beta C_{i^*}$ (\emph{Local fit}) and, via index lookup on \emph{Paired codes}, the single initial state $\hat{s}$ whose rollout $g_F(\hat{s}) = \sum_{j=1}^K \beta_j g_F(S_{i^*,j})$ (\emph{Whole-window fit}) jointly explains all six blocks. Combining the tangent residual $d_\parallel = \|\delta - \hat{\alpha}^\top V_{i^*}\|_2$ with the extrapolation penalty defines the \emph{State residual}:
\begin{equation}
  S = \|\delta - \hat{\alpha}^\top V_{i^*}\|_2^2 + \eta \|\hat{\alpha}\|_2^2 ,
  \label{eq:state_res}
\end{equation}
so that $L + S = \|(w - g_F(\hat{s}))\mathcal{W}\|_2^2 + \eta\|\hat{\alpha}\|_2^2$. The next two propositions establish the cavity lower bound of $S$ and the consistency gain of enforcing a single shared initial state across the window.

\begin{proposition}[Local Interpolation Bound and Cavity Extrapolation Lower Bound]
\label{prop:cavity}
Write $(u)_+ = \max(u, 0)$. Under the adaptive penalty in Eq.~\eqref{eq:adaptive_eta}, the State residual $S$ satisfies
\begin{equation}
  \frac{\eta}{\eta + e_{i^*}}\ell^2 \le S \le \ell^2, \qquad S \ge \ell(\ell - r_{i^*})_+ .
  \label{eq:cavity_bounds}
\end{equation}
\end{proposition}

\begin{proof}
Evaluating the objective at $\alpha = 0$ gives $S \le \ell^2$. Substituting Eq.~\eqref{eq:closed_ridge} into Eq.~\eqref{eq:state_res} and applying the Woodbury identity yields $S = \delta(I_k + \eta^{-1}V_{i^*}^\top V_{i^*})^{-1}\delta^\top$. Since $\lambda_{\max}(V_{i^*}^\top V_{i^*}) \le \operatorname{tr}(V_{i^*}^\top V_{i^*}) = \|V_{i^*}\|_F^2 = e_{i^*}$, we obtain $S \ge \frac{\eta}{\eta + e_{i^*}}\ell^2$. Whenever $\ell > r_{i^*} > 0$, Eq.~\eqref{eq:adaptive_eta} ensures $\eta \ge e_{i^*}(\ell / r_{i^*} - 1)$, so $\frac{\eta}{\eta + e_{i^*}} \ge 1 - r_{i^*}/\ell$ and hence $S \ge \ell(\ell - r_{i^*})$. If $r_{i^*} = 0$, then $V_{i^*} = 0$ and $S = \ell^2$; if $\ell \le r_{i^*}$, $S \ge 0$ gives the bound trivially.
\end{proof}

Proposition~\ref{prop:cavity} guarantees that for normal queries falling in sampling gaps between adjacent anchors ($\ell \le r_{i^*}$), the small baseline ridge permits smooth tangential interpolation ($S \ll \ell^2$); conversely, for anomalies falling into an interior cavity beyond the local sampling radius ($\ell > r_{i^*}$, such as an amplitude collapse to the center of a limit cycle), the growing penalty $\eta$ enforces a strictly positive lower bound $\ell(\ell - r_{i^*})$ even if the local tangent hyperplane passes through the query.

\begin{proposition}[Consistency Cost of Sharing a Single Initial State]
\label{prop:shared_cost}
For fixed chart parameters and positive weights $a, b > 0$, partition $y_* = \sqrt{a}(z - q Q^\top) + \sqrt{b}\,\delta Q^\top$ and $D_* = \sqrt{b}\,V_{i^*} Q^\top$ into $B = 6$ blocks $\{(y_{*,b}, D_{*,b})\}_{b=1}^B$ of width $d$ in the $\mathcal{W}$-weighted window coordinates. If the shared-state constraint is relaxed so each block independently minimizes $\|y_{*,b} - \alpha^\top D_{*,b}\|_2^2 + \lambda\|\alpha\|_2^2$ ($\lambda = b\eta / B > 0$) at $\alpha_b$ with total unconstrained cost $J_{\mathrm{free}}$, and $\Delta_b = \hat{\alpha} - \alpha_b$, then $J = aL + bS$ satisfies
\begin{equation}
  J - J_{\mathrm{free}} = \sum_{b=1}^{B} \left( \|\Delta_b^\top D_{*,b}\|_2^2 + \lambda \|\Delta_b\|_2^2 \right) \ge 0 ,
  \label{eq:shared_gap}
\end{equation}
with equality if and only if all six blocks select the exact same state coefficients ($\alpha_1 = \dots = \alpha_B = \hat{\alpha}$).
\end{proposition}

\begin{proof}
Because $(z - q Q^\top)Q = 0$ and $Q^\top Q = I_k$, summing the $B$ block objectives yields $aL + b(\|\delta - \alpha^\top V_{i^*}\|_2^2 + \eta\|\alpha\|_2^2)$, whose unique global minimum is $J$ at $\hat{\alpha}$. Expanding each quadratic block objective around its stationary point $\alpha_b$ eliminates linear terms and sums directly to Eq.~\eqref{eq:shared_gap}; $\lambda > 0$ implies equality if and only if $\Delta_b = 0$ for all $b$.
\end{proof}

Proposition~\ref{prop:shared_cost} explains why CISE detects cross-time dynamical anomalies that evade local reconstruction: under an abrupt phase jump or frequency shift, individual blocks may each resemble some historical state ($J_{\mathrm{free}}$ small), yet their implied initial states conflict ($\Delta_b \ne 0$), producing a strictly positive consistency penalty $J - J_{\mathrm{free}} > 0$.

\subsection{Residual Calibration, Offline/Online Scoring, and Complexity}
\label{sec:scoring}

\paragraph{Quantile Calibration and Residual Fusion.}
Because $L$ and $S$ act on spaces of dimensions $m - k$ and $k$, respectively, CISE evaluates both residuals on reference calibration windows (masking charts whose $K$ anchors overlap the query in time to prevent self-matching; see Appendix~\ref{app:impl}). Using high-quantile reference spreads $\sigma_L, \sigma_S$ (floored at $10^{-4}$) of $L/m$ and $S/m$, CISE sets inverse-scale weights $a, b$ (\emph{Calibration}) and forms the fused window cost $J$ (\emph{Residual fusion}):
\begin{equation}
  J = a L + b S, \quad a = \sqrt{(\sigma_L + \sigma_S)/\sigma_L}, \quad b = \sqrt{(\sigma_L + \sigma_S)/\sigma_S} .
  \label{eq:fusion_weights}
\end{equation}
Tighter normal distributions receive higher weights, while $b > 0$ and the $\alpha$-independence of $L$ leave the optimal estimate in Eq.~\eqref{eq:closed_ridge} unchanged. The normalized window score at right endpoint $t$ is $E_t = \gamma_t J / m$, where $\gamma_t \in \{0.1, 1\}$ equals $1$ except during monotone returns toward the mean on ultra-slow drift signals. Algorithm~\ref{alg:cise} summarizes per-window scoring; line~7 is needed only when explicit state or trajectory explanations are requested.

\begin{algorithm}[t]
\caption{CISE Per-Window Constrained Initial State Scoring}
\label{alg:cise}
\begin{algorithmic}[1]
\Require Query block trajectory $w_t \in \R^m$, subspace $(c_0, D, \mathcal{W}, Q)$, atlas $\{(c_j, S_j, P_j, V_j, e_j, r_j)\}_{j=1}^M$, weights $(a, b)$, damping $\gamma_t \in \{0.1, 1\}$
\Ensure Residuals $(L, S)$, window score $E_t$ (and optional $\hat{s}$, $g_F(\hat{s})$)
\State $z \gets (w_t - c_0)\mathcal{W}$, \quad $q \gets z Q$, \quad $L \gets \|z - q Q^\top\|_2^2$
\State $i^* \gets \arg\min_{1 \le j \le M}(\|c_j\|_2^2 - 2 q c_j^\top)$, \quad $\delta \gets q - c_{i^*}$, \quad $\ell \gets \|\delta\|_2$
\State Compute adaptive ridge $\eta$ via Eq.~\eqref{eq:adaptive_eta}
\State Solve $\le 5 \times 5$ SPD system $(V_{i^*}V_{i^*}^\top + \eta I_K)\hat{\alpha} = V_{i^*}\delta^\top$
\State $S \gets \|\delta - \hat{\alpha}^\top V_{i^*}\|_2^2 + \eta \|\hat{\alpha}\|_2^2$
\If{trajectory explanation is requested}
  \State $\beta \gets \mathbf{e}_1^\top + \hat{\alpha}^\top P_{i^*} J_K$, \quad $\hat{s} \gets \beta S_{i^*}$, \quad $g_F(\hat{s}) \gets c_0 + \hat{s} D$
\EndIf
\State \Return $L,\; S,\; E_t = \gamma_t(a L + b S)/m$
\end{algorithmic}
\end{algorithm}

\paragraph{Unified Offline Localization and Causal Online Detection.}
Using the same fitted dynamics $F$ and manifold atlas, CISE supports both temporal inference modes (detailed in Appendix~\ref{app:impl}):
\begin{itemize}
  \item \textbf{Causal Online Detection ($s_{\mathrm{on}}(t)$):} Upon arrival of $x_t$, CISE evaluates Algorithm~\ref{alg:cise} on the latest completed window $X_{t-W+1:t}$ (outputting zero before the first full window), normalizes excess over the reference calibration median and spread, and combines it with strictly causal one-step cross-sensor innovation and reference-only fine-window local affine residuals to capture single-point spikes smoothed by $\Delta$-averaging. No future observations or centered filters are used, ensuring $s_{\mathrm{on}}(t)$ depends solely on $X_{1:t}$.
  \item \textbf{Offline Anomaly Localization ($s_{\mathrm{off}}(t)$):} Given a complete archive $X_{1:T}$, right-edge assignment introduces a half-window ($3\Delta$) lag. Offline scoring evaluates $E_t$ at stride $\max(1, \lfloor \Delta/2 \rfloor)$, aligns each score to its geometric window center $t + 1 - 3\Delta$ via linear interpolation, and fuses multi-resolution fine-scale residuals with centered moving-average smoothing.
\end{itemize}

\paragraph{Computational Complexity.}
With window dimension $m = 6d$, state dimension $k \le 32$, anchor count $M \le 1024$, neighborhood size $K \le 5$, and $r_W \le m$ active metric directions ($r_W = 0$ for $\mathcal{W} = I_m$), offline spectral decomposition and thin QR cost $O(Mm^2 + m^3)$, while chart precomputation costs $O\big(M^2(k + \log M) + M(K^2 k + K^3)\big)$. At query time, given running block means, Algorithm~\ref{alg:cise} costs $O\big(m(1 + r_W + k) + Mk + K^2 k + K^3\big)$ per window ($K^3 \le 125$) with $O(m^2 + MKk)$ memory. Because $(M, k, K)$ are bounded by small constants, offline scoring scales linearly in sequence length as $O(T)$, and online streaming updates run in $O(1)$ time and space per timestamp on CPU.

\section{Experimental Evaluation}
\label{sec:experiments}

We evaluate CISE across univariate, multivariate, causal streaming, and zero-shot cross-entity benchmarks to answer four research questions:
\begin{itemize}
  \item \textbf{RQ1 (Main Benchmark Accuracy):} Without external corpus pretraining or gradient iterations, how does CISE perform on the 350 univariate and 180 multivariate series of TSB-AD compared with statistical retrieval, deep neural, and pretrained foundation models?
  \item \textbf{RQ2 (Causal Online Detection \& Cross-Entity Transfer):} Using its unified block-trajectory representation and shared dynamics, how effectively does CISE support strictly causal online detection, multi-entity shared references, and zero-shot transfer to unseen machines?
  \item \textbf{RQ3 (Orthogonal Mechanism \& Ablation Analysis):} Do the Law residual $L$ and State residual $S$ selectively capture dynamical violations and state-manifold violations as predicted by Theorem~\ref{thm:orthogonal}, and how much do the shared single-state constraint (Proposition~\ref{prop:shared_cost}) and local affine manifold model (Proposition~\ref{prop:cavity}) contribute on real data?
  \item \textbf{RQ4 (Multi-Metric Consistency \& CPU Efficiency):} Does CISE maintain consistent performance across diverse evaluation metrics and prefix-cleaned subsets, and what runtime speedup does its closed-form CPU solver achieve?
\end{itemize}

\subsection{Experimental Setup}
\label{sec:setup}

\paragraph{Benchmarks and Protocols.}
We evaluate two complementary reference regimes corresponding to single-series prefix fitting ($N = 1$) and multi-entity shared or zero-shot cross-entity fitting ($N > 1$):
\begin{enumerate}
  \item \textbf{TSB-AD Heterogeneous Benchmark (530 Series):} We use the official TSB-AD evaluation lists at repository snapshot \texttt{2d7471e}~\cite{liu2024elephant,tsbadleaderboard2026}, comprising \textbf{TSB-AD-U} (350 univariate series across 23 data sources; 18.16M timestamps) and \textbf{TSB-AD-M} (180 multivariate series across 17 data sources; 19.59M timestamps), totaling 37.75M timestamps across server telemetry, spacecraft monitoring, industrial control, clinical biosignals, and environmental sensing. Following the official semi-supervised runner protocol, missing rows are dropped, each detector fits exclusively on the designated prefix without access to labels, filenames, source identifiers, or evaluation window lengths, and continuous scores are produced over the full record. To verify stability against benchmark artifacts, we also evaluate two filtered subsets identically across paired methods: the \emph{Clean-Prefix} subset excluding files whose reference prefix contains positive anomaly labels (retaining 315 U and 160 M series), and the \emph{Distinct} subset excluding duplicate feature matrices (retaining 334 U and 161 M series).
  \item \textbf{Multi-Entity Shared Reference (\texttt{Shared-5}) and Zero-Shot Transfer (\texttt{SMD Transfer}):} (\emph{i}) \texttt{Shared-5} pools normal training segments across entities (preserving series boundaries; first 80\% for fitting shared dynamics and manifold charts, remaining 20\% for unlabeled calibration) within five multi-entity suites totaling 143 series: spacecraft telemetry \textbf{MSL} (27 series) and \textbf{SMAP} (53)~\cite{hundman2018detecting}, server metrics \textbf{PSM} (1)~\cite{abdulaal2021ransyncoders} and \textbf{SMD} (28 machines)~\cite{su2019omnianomaly}, and industrial pump trials \textbf{SKAB} (34)~\cite{katser2020skab}, aggregated by equal macro-averaging across the five suites. (\emph{ii}) \texttt{SMD Transfer} partitions the 28 SMD servers into their three official machine groups (8, 9, and 11 machines) for 3-fold leave-one-group-out evaluation: each fold fits and calibrates exclusively on the two source groups and evaluates \emph{zero-shot} on the held-out target group in both strictly causal online mode ($s_{\mathrm{on}}(t)$) and offline localization mode ($s_{\mathrm{off}}(t)$), with no target training data or labels used.
\end{enumerate}

\paragraph{Baselines.}
Aligned with the three families in Section~\ref{sec:related}, we compare against representative detectors on TSB-AD: (1) \emph{Statistical, subspace, and retrieval methods}: \texttt{IForest}~\cite{liu2008isolation}, \texttt{PCA / Sub-PCA}~\cite{paparrizos2022tsb}, \texttt{KNN / Sub-KNN}, \texttt{MatrixProfile}~\cite{yeh2016matrix}, \texttt{KShapeAD}~\cite{paparrizos2022tsb}, \texttt{MMPAD}~\cite{yeh2024mmpad}, and top recent TSB-AD retrieval entries \texttt{HYDRA\_Exact}, \texttt{MSGeomAD}, \texttt{DR-kNN}, and \texttt{DualRefKNN}~\cite{tsbadleaderboard2026}; (2) \emph{Deep representation and streaming neural models}: \texttt{Anomaly\allowbreak Transformer}~\cite{xu2022anomaly}, \texttt{TranAD}~\cite{tuli2022tranad}, \texttt{FITS}~\cite{xu2024fits}, \texttt{TimesNet}~\cite{wu2023timesnet}, \texttt{Omni\allowbreak Anomaly}~\cite{su2019omnianomaly}, \texttt{USAD}~\cite{audibert2020usad}, \texttt{xLSTMAD}~\cite{faber2025xlstmad}, streaming detectors \texttt{Stream\allowbreak VAE}~\cite{ozer2025streamvae} and \texttt{AxonAD}~\cite{ozer2026axonad}, and multi-view neural entries \texttt{PrismAD} and \texttt{NeuroPrism}~\cite{tsbadleaderboard2026}; and (3) \emph{Pretrained foundation models}: \texttt{OFA}~\cite{zhou2023ofa}, \texttt{MOMENT (FT)}~\cite{goswami2024moment}, \texttt{TSPulse} (zero-shot \texttt{ZS} and fine-tuned \texttt{FT})~\cite{ekambaram2025tspulse}, \texttt{Time-RCD}~\cite{lan2026timercd}, \texttt{TiFAD}, \texttt{CHARM (kNN)}~\cite{dutta2026charm}, and the 0.2B-parameter \texttt{TopoVoid-0.2B} (\texttt{TopoVoid\allowbreak-0.2B\allowbreak-Acoustic})~\cite{tsbadleaderboard2026}. Baseline TSB-AD scores are computed directly from the per-file evaluation tables archived in the public repository at \texttt{2d7471e} aligned by filename, while CISE is evaluated locally using the unmodified repository dispatcher and metric evaluator. On \texttt{Shared-5} and \texttt{SMD Transfer}, we compare under identical causal right-edge splits against \texttt{IForest} (100 trees), \texttt{PCA} (90\% variance), 4th-order ridge \texttt{VAR}, 5-neighbor \texttt{KNN}, and 3-seed means (seeds 7, 42, 123) of \texttt{USAD} and \texttt{TranAD}.

\paragraph{Metrics, Statistical Tests, and CPU Implementation.}
We use threshold-free \textbf{VUS-PR}~\cite{paparrizos2022volume} as the primary metric and additionally report \textbf{VUS-ROC}, \textbf{AUC-PR}, \textbf{AUC-ROC}, \textbf{Standard-F1}, \textbf{PA-F1}, \textbf{Event-based-F1}, \textbf{R-based-F1}, \textbf{Affiliation-F}~\cite{huet2022affiliation}, and per-series wall-clock runtime (\textbf{Time}). Paired differences ($\text{CISE} - \text{baseline}$) are accompanied by 95\% confidence intervals from 10,000 source-cluster bootstrap resamples (seed 2026), file-level win/tie/loss counts ($|\Delta| \le 10^{-12}$ counted as ties), and two-sided group/record sign-flip tests with Holm step-down multiplicity adjustment~\cite{holm1979}. CISE is implemented in Python (\texttt{NumPy}, \texttt{SciPy}, \texttt{scikit-learn}) and executed on a CPU restricting each worker to a single BLAS numerical thread (\texttt{OMP\_NUM\_THREADS=1}, \texttt{OPENBLAS\_NUM\_THREADS=1}), using the exact same default configuration ($B = 6, k \le 32, M \le 1024, K = \min(5, M)$, empty tuning grid \texttt{\{\}}) across all benchmarks.

\subsection{Main Benchmark Performance (RQ1)}
\label{sec:exp_main}

\begin{table*}[t]
\centering
\caption{Performance ranking across 22 representative dual-track detectors on TSB-AD-U ($n=350$) and TSB-AD-M ($n=180$), ordered by equal-track mean VUS-PR. Bold denotes the best score per column and underline denotes the second best. CISE is our local CPU run under the official evaluator; competitor rows are aligned from the archived TSB-AD tables (\texttt{2d7471e}).}
\label{tab:tsbad_main}
\small
\setlength{\tabcolsep}{3.6pt}
\begin{tabularx}{\textwidth}{c l l Y Y Y Y Y Y}
\toprule
Rank & Method & Paradigm & U (350) & U-Clean & M (180) & M-Clean & Dual Mean & CISE Lead \\
\midrule
\rowcolor{ciseflag}
\textbf{\#1} & \textbf{CISE (Ours, CPU)} & \textbf{Constrained Initial State} & \underline{0.7207} & 0.7230 & \textbf{0.6506} & \textbf{0.6517} & \textbf{0.6856} & \textbf{Reference} \\
\#2  & \texttt{TopoVoid-0.2B}      & Pretrained Foundation     & \textbf{0.7308} & \textbf{0.7296} & 0.5716 & 0.5626 & \underline{0.6512} & \textcolor{ciseaccent}{\textbf{+5.3\%}} \\
\rowcolor{cisezebra}
\#3  & \texttt{DualRefKNN}         & Statistical \& Retrieval  & 0.7192 & \underline{0.7267} & 0.5692 & 0.5703 & 0.6442 & \textcolor{ciseaccent}{\textbf{+6.4\%}} \\
\#4  & \texttt{DR-kNN}             & Statistical \& Retrieval  & 0.7172 & 0.7187 & 0.5657 & 0.5571 & 0.6415 & \textcolor{ciseaccent}{\textbf{+6.9\%}} \\
\rowcolor{cisezebra}
\#5  & \texttt{NeuroPrism}         & Deep \& Streaming Neural  & 0.6713 & 0.6796 & \underline{0.5764} & \underline{0.5806} & 0.6239 & \textcolor{ciseaccent}{\textbf{+9.9\%}} \\
\#6  & \texttt{PrismAD}            & Deep \& Streaming Neural  & 0.6610 & 0.6680 & 0.5645 & 0.5696 & 0.6127 & \textcolor{ciseaccent}{\textbf{+11.9\%}} \\
\rowcolor{cisezebra}
\#7  & \texttt{CHARM (kNN)}        & Pretrained Foundation     & 0.6776 & 0.6898 & 0.5394 & 0.5370 & 0.6085 & \textcolor{ciseaccent}{\textbf{+12.7\%}} \\
\#8  & \texttt{TiFAD}              & Pretrained Foundation     & 0.6841 & 0.6887 & 0.5021 & 0.4946 & 0.5931 & \textcolor{ciseaccent}{\textbf{+15.6\%}} \\
\cmidrule(lr){1-9}
\rowcolor{cisezebra}
\#9  & \texttt{HYDRA\_Exact}       & Statistical \& Retrieval  & 0.6530 & 0.6516 & 0.4348 & 0.4069 & 0.5439 & \textcolor{ciseaccent}{\textbf{+26.1\%}} \\
\#10 & \texttt{TSPulse (FT)}       & Pretrained Foundation     & 0.5516 & 0.5396 & 0.3866 & 0.3481 & 0.4691 & \textcolor{ciseaccent}{\textbf{+46.2\%}} \\
\rowcolor{cisezebra}
\#11 & \texttt{AxonAD}             & Deep \& Streaming Neural  & 0.4342 & 0.4266 & 0.4954 & 0.4848 & 0.4648 & \textcolor{ciseaccent}{\textbf{+47.5\%}} \\
\#12 & \texttt{StreamVAE}          & Deep \& Streaming Neural  & 0.4508 & 0.4374 & 0.4353 & 0.4171 & 0.4431 & \textcolor{ciseaccent}{\textbf{+54.8\%}} \\
\rowcolor{cisezebra}
\#13 & \texttt{TSPulse (ZS)}       & Pretrained Foundation     & 0.4801 & 0.4601 & 0.3610 & 0.3193 & 0.4206 & \textcolor{ciseaccent}{\textbf{+63.0\%}} \\
\#14 & \texttt{Time-RCD}           & Pretrained Foundation     & 0.5224 & 0.5058 & 0.3168 & 0.3291 & 0.4196 & \textcolor{ciseaccent}{\textbf{+63.4\%}} \\
\rowcolor{cisezebra}
\#15 & \texttt{MMPAD}              & Statistical \& Retrieval  & 0.4399 & 0.4259 & 0.3539 & 0.3100 & 0.3969 & \textcolor{ciseaccent}{\textbf{+72.8\%}} \\
\#16 & \texttt{xLSTMAD}            & Deep \& Streaming Neural  & 0.3983 & 0.3840 & 0.3923 & 0.3721 & 0.3953 & \textcolor{ciseaccent}{\textbf{+73.5\%}} \\
\cmidrule(lr){1-9}
\rowcolor{cisezebra}
\#17 & \texttt{PCA / Sub-PCA}      & Statistical \& Retrieval  & 0.4234 & 0.4042 & 0.3096 & 0.2659 & 0.3665 & \textcolor{ciseaccent}{\textbf{+87.1\%}} \\
\#18 & \texttt{USAD}               & Deep \& Streaming Neural  & 0.3612 & 0.3439 & 0.3041 & 0.2699 & 0.3326 & \textcolor{ciseaccent}{\textbf{+106.1\%}} \\
\rowcolor{cisezebra}
\#19 & \texttt{OmniAnomaly}        & Deep \& Streaming Neural  & 0.2914 & 0.2646 & 0.3122 & 0.2756 & 0.3018 & \textcolor{ciseaccent}{\textbf{+127.2\%}} \\
\#20 & \texttt{IForest}            & Statistical \& Retrieval  & 0.2980 & 0.2671 & 0.2025 & 0.1545 & 0.2503 & \textcolor{ciseaccent}{\textbf{+174.0\%}} \\
\rowcolor{cisezebra}
\#21 & \texttt{TimesNet}           & Deep \& Streaming Neural  & 0.2624 & 0.2269 & 0.1855 & 0.1419 & 0.2239 & \textcolor{ciseaccent}{\textbf{+206.2\%}} \\
\#22 & \texttt{AnomalyTransformer} & Deep \& Streaming Neural  & 0.1195 & 0.0820 & 0.1184 & 0.0716 & 0.1189 & \textcolor{ciseaccent}{\textbf{+476.4\%}} \\
\bottomrule
\end{tabularx}
\end{table*}

\begin{figure*}[t]
  \centering
  \includegraphics[width=\textwidth]{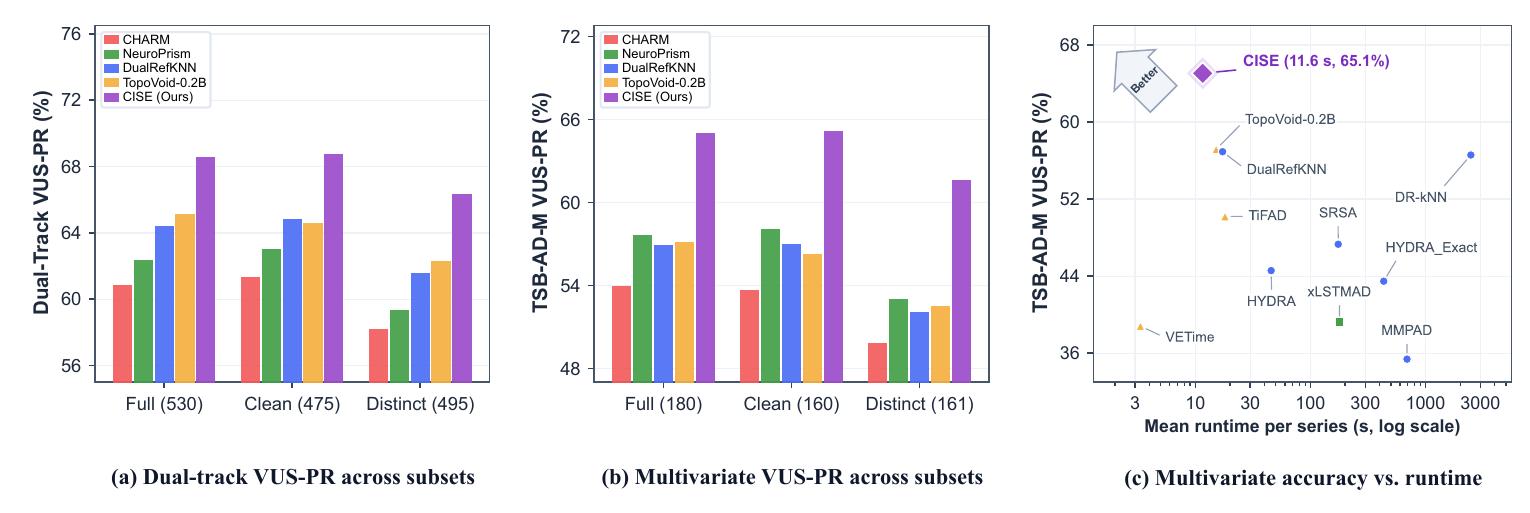}
  \caption{TSB-AD benchmark comparison across subsets and accuracy--latency trade-off. (a) Dual-track mean VUS-PR (\%) across the Full ($530$), Clean-Prefix ($475$), and Distinct ($495$) evaluation sets. (b) Multivariate VUS-PR (\%) on TSB-AD-M across Full ($180$), Clean-Prefix ($160$), and Distinct ($161$) sets. (c) Multivariate VUS-PR versus mean runtime per series (log scale), positioning CISE in the upper-left low-latency, high-accuracy region ($11.6$~s mean CPU time per series).}
  \Description{Three-panel figure showing grouped vertical bar charts for dual-track and multivariate VUS-PR across Full, Clean, and Distinct subsets, followed by a semi-log accuracy versus runtime plot on TSB-AD-M.}
  \label{fig:tsbad_overview}
\end{figure*}

Table~\ref{tab:tsbad_main} ranks 22 representative dual-track detectors from highest to lowest equal-track mean VUS-PR across the 530 TSB-AD series, alongside Clean-Prefix scores and CISE's relative percentage lead (among univariate-only baselines omitted from the dual-track ranking, \texttt{MatrixProfile} scores 0.3496, \texttt{MOMENT (FT)} 0.3857, \texttt{KShapeAD} 0.4008, and \texttt{MSGeomAD} 0.7011, all below CISE's 0.7207). Figure~\ref{fig:tsbad_overview} visualizes the resulting performance hierarchy and accuracy--runtime trade-off.

\paragraph{Overall Dual-Track Performance.}
Without external pretraining corpora or GPU optimization, CISE achieves the highest equal-track mean VUS-PR of \textbf{0.6856} (and \textbf{0.6874} on the Clean-Prefix subset), outperforming the second-ranked 0.2B-parameter foundation model \texttt{TopoVoid-0.2B} (0.6512) by \textbf{+5.3\%} (+0.0344), the leading retrieval detectors \texttt{DualRefKNN} (0.6442) and \texttt{DR-kNN} (0.6415) by \textbf{+6.4\%} and \textbf{+6.9\%}, the leading deep multi-view detector \texttt{NeuroPrism} (0.6239) by \textbf{+9.9\%}, and \texttt{CHARM (kNN)} (0.6085) by \textbf{+12.7\%}. Whereas several strong competitors specialize primarily in single-channel waveform matching or multi-channel neural reconstruction, CISE maintains consistently high accuracy across both regimes through its unified block-trajectory representation.

\paragraph{Multivariate Track Leadership.}
On the 180 multivariate series of \textbf{TSB-AD-M} (Figure~\ref{fig:tsbad_overview}b), CISE reaches a mean VUS-PR of \textbf{0.6506} (\textbf{0.6517} on Clean-Prefix and \textbf{0.6164} on the 161-series Distinct subset), establishing a substantial margin over every baseline family. Relative to \texttt{NeuroPrism} (0.5764), the strongest archived multivariate entry, CISE improves mean VUS-PR by \textbf{+12.9\%} ($+0.0741$, 95\% source-cluster bootstrap CI $[+0.0089, +0.1297]$), winning 129 of 180 series and leading on 11 of the 17 data sources. Relative to \texttt{TopoVoid-0.2B} (0.5716) and \texttt{DualRefKNN} (0.5692), CISE improves by \textbf{+13.8\%} ($+0.0789$, 115W/1T/64L) and \textbf{+14.3\%} ($+0.0814$, 122W/1T/57L); relative to foundation models \texttt{CHARM (kNN)} (0.5394) and \texttt{TiFAD} (0.5021), it improves by \textbf{+20.6\%} ($+0.1111$, 95\% CI $[+0.0716, +0.1583]$, 137W/0T/43L) and \textbf{+29.6\%}; and relative to classical \texttt{PCA} (0.3096) and \texttt{USAD} (0.3041), it more than doubles VUS-PR (+110.1\% and +113.9\%). Two structural mechanisms drive this multivariate advantage: the precision metric $\mathcal{W}$ amplifies weakly excited inter-sensor coupling directions so subtle relational breakdowns are not drowned out by high-variance oscillations, and the shared operator $F$ requires all channels across the six-block window to evolve from one common initial state.

\begin{table*}[t]
\centering
\caption{Multi-entity shared-reference (\texttt{Shared-5}, $n=143$) and zero-shot leave-one-group-out cross-entity transfer (\texttt{SMD Transfer}, $n=28$ servers across 3 folds) VUS-PR comparison, ordered by causal online Macro-5 performance. Bold and underline mark the best and second-best causal online methods; the top reference row reports offline CISE using the exact same fitted dynamics $F$ and manifold atlas.}
\label{tab:fleet}
\small
\setlength{\tabcolsep}{4.0pt}
\begin{tabularx}{\textwidth}{l c YYYYY Y YYYY}
\toprule
& & \multicolumn{6}{c}{\texttt{Shared-5} Multi-Entity Reference ($n=143$)} & \multicolumn{4}{c}{\texttt{SMD} Zero-Shot Transfer ($n=28$)} \\
\cmidrule(lr){3-8}\cmidrule(lr){9-12}
Rank / Method & Mode & MSL & SMAP & PSM & SKAB & SMD & Macro-5 & Fold 1 & Fold 2 & Fold 3 & Mean \\
\midrule
\textbf{CISE (Offline Ref.)} & Offline & 0.6171 & 0.7193 & 0.5018 & 0.5872 & 0.5116 & \textbf{0.5874} & 0.5099 & 0.4631 & 0.3286 & \textbf{0.4237} \\
\midrule
\rowcolor{ciseflag}
\textbf{\#1 CISE (Ours)} & \textbf{Causal} & \textbf{0.5055} & \textbf{0.4775} & \textbf{0.5076} & \underline{0.7774} & \textbf{0.4885} & \textbf{0.5513} & \underline{0.4263} & \textbf{0.4618} & \textbf{0.3166} & \textbf{0.3946} \\
\#2 \texttt{KNN}     & Causal & 0.2537 & 0.1683 & 0.4696 & \textbf{0.7790} & \underline{0.4214} & \underline{0.4184} & 0.3412 & 0.4001 & 0.2358 & 0.3187 \\
\rowcolor{cisezebra}
\#3 \texttt{PCA}     & Causal & 0.2200 & 0.1969 & \underline{0.4949} & 0.7765 & 0.3506 & 0.4078 & 0.3449 & 0.2382 & 0.2167 & 0.2603 \\
\#4 \texttt{TranAD}  & Causal & 0.2163 & 0.1769 & 0.4092 & 0.7239 & 0.3160 & 0.3685 & 0.3424 & 0.2700 & 0.1998 & 0.2631 \\
\rowcolor{cisezebra}
\#5 \texttt{VAR}     & Causal & 0.2002 & 0.1831 & 0.4385 & 0.5297 & 0.3959 & 0.3495 & \textbf{0.4513} & \underline{0.4512} & \underline{0.2545} & \underline{0.3739} \\
\#6 \texttt{USAD}    & Causal & \underline{0.2774} & \underline{0.1840} & 0.3293 & 0.7484 & 0.1295 & 0.3337 & 0.1452 & 0.1642 & 0.0803 & 0.1258 \\
\rowcolor{cisezebra}
\#7 \texttt{IForest} & Causal & 0.1847 & 0.1804 & 0.4462 & 0.4631 & 0.2158 & 0.2980 & 0.2471 & 0.2976 & 0.1299 & 0.2173 \\
\bottomrule
\end{tabularx}
\end{table*}

\paragraph{Univariate Track Accuracy Without Pretraining.}
On the 350 univariate series of \textbf{TSB-AD-U}, CISE achieves a mean VUS-PR of \textbf{0.7207} (per-series median \textbf{0.8463}; Clean-Prefix mean \textbf{0.7230}; Distinct mean \textbf{0.7110}), ranking \textbf{first among all training-free statistical and non-pretrained methods} (ahead of \texttt{DualRefKNN} at 0.7192 with 169W/24T/157L, \texttt{DR-kNN} at 0.7172, \texttt{MSGeomAD} at 0.7011, \texttt{NeuroPrism} at 0.6713, \texttt{Sub-PCA} at 0.4234, and \texttt{MatrixProfile} at 0.3496). Without any pretraining overhead, CISE matches the top tier of the 0.2B-parameter pretrained \texttt{TopoVoid-0.2B} (0.7308; paired difference $-0.0101$ with 95\% CI $[-0.0665, +0.0732]$ spanning zero), while outperforming pretrained foundation models \texttt{TiFAD} (0.6841, 198W/22T/130L), \texttt{CHARM (kNN)} (0.6776, 184W/13T/153L), and \texttt{TSPulse (FT)} (0.5516, 245W/16T/89L). Five-anchor local affine tangent fitting allows CISE to interpolate smoothly across unsampled phases of periodic signals while penalizing amplitude collapse into interior manifold cavities.

\subsection{Causal Online Detection and Cross-Entity Generalization (RQ2)}
\label{sec:exp_fleet}

Table~\ref{tab:fleet} evaluates real-time streaming inference and cross-entity generalization on \texttt{Shared-5} (143 series) and \texttt{SMD Transfer} (28 held-out servers).

\paragraph{Streaming Detection Under Shared Multi-Entity References.}
Under strictly causal right-edge scoring ($O(1)$ per-step update with zero future lookahead), CISE achieves a Macro-5 VUS-PR of \textbf{0.5513} (mean AUC-PR 0.5240, AUC-ROC 0.7821), ranking first on four of the five suites (MSL, SMAP, PSM, SMD) and virtually tied on SKAB (0.7774 vs.\ 0.7790). Overall, causal CISE exceeds the strongest external baseline \texttt{KNN} (0.4184) by \textbf{+31.8\%} ($+0.1329$, 95\% CI $[+0.1031, +0.1626]$), \texttt{PCA} (0.4078) by \textbf{+35.2\%}, \texttt{TranAD} (0.3685) by \textbf{+49.6\%}, and \texttt{USAD} (0.3337) by \textbf{+65.2\%}. Gains are most pronounced on heterogeneous spacecraft telemetry suites MSL (27 entities) and SMAP (53 entities), where distinct telemetry entities operate around different steady-state baselines and initial phases: standard distance and autoencoder baselines conflate cross-entity baseline diversity with anomalies (scoring below 0.28), whereas CISE's causal prefix baseline alignment and shared dynamical projection raise causal VUS-PR to \textbf{0.5055} on MSL and \textbf{0.4775} on SMAP (and further to \textbf{0.6171} and \textbf{0.7193} in offline localization mode, reaching \textbf{0.5874} Macro-5).

\paragraph{Zero-Shot Cross-Entity Transfer to Unseen Machines.}
When entire server groups in SMD are held out with zero target training data, neural reconstructors degrade sharply under cross-machine distribution shift (\texttt{USAD} drops to 0.1258 and \texttt{TranAD} to 0.2631), while static \texttt{PCA} (0.2603) and \texttt{KNN} (0.3187) remain sensitive to inter-machine operating shifts. By contrast, autoregressive \texttt{VAR} rises to second place (0.3739), empirically supporting our central observation that \emph{underlying state-transition dynamics remain far more invariant across homogeneous machines than raw waveform distributions}. By combining multi-step open-loop shared dynamics with local manifold constraints and causal operating-level alignment, CISE achieves the highest zero-shot causal VUS-PR of \textbf{0.3946} (AUC-ROC \textbf{0.8447}) and offline VUS-PR of \textbf{0.4237} (AUC-PR \textbf{0.5007}, AUC-ROC \textbf{0.8781}), outperforming \texttt{KNN} by \textbf{+23.8\%}, \texttt{TranAD} by \textbf{+50.0\%}, and \texttt{USAD} by \textbf{+213.7\%}. In cross-fleet deployment, CISE's anomaly rankings transfer directly zero-shot, while hard binary alarm thresholds on drifted installations can be refined via lightweight quantile recalibration on a short unlabeled target prefix.

\subsection{Orthogonal Mechanism Verification and Ablation Study (RQ3)}
\label{sec:exp_ablation}

\begin{figure*}[t]
  \centering
  \includegraphics[width=\textwidth]{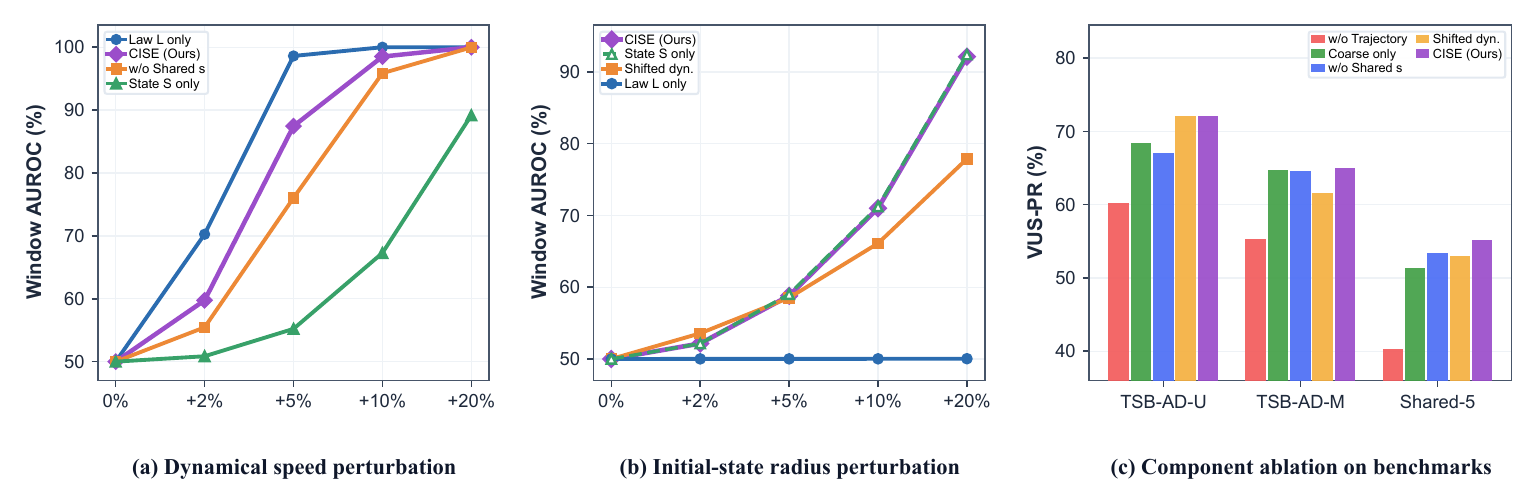}
  \caption{Orthogonal residual verification and real-benchmark component ablations. (a) Second-half angular speed perturbation sweep ($0\%$ to $+20\%$) on 20 noisy planar oscillator fits, showing selective response of Law residual $L$ and the 20/20 win consistency gain of sharing a single initial state (\texttt{CISE}) over independent block fits (\texttt{w/o Shared s}, Proposition~\ref{prop:shared_cost}). (b) Whole-window initial-state radius perturbation sweep ($0\%$ to $+20\%$), confirming orthogonal selectivity of State residual $S$ while Law residual $L$ stays flat at $50.0\%$ chance (Theorem~\ref{thm:orthogonal}). (c) Grouped VUS-PR (\%) comparison of core component ablations across \texttt{TSB-AD-U}, \texttt{TSB-AD-M}, and causal \texttt{Shared-5}.}
  \Description{Three-panel figure showing monotonic AUROC curves under angular speed perturbations on the left, AUROC curves under initial-state radius perturbations in the middle, and grouped bar comparisons of component ablations across three benchmarks on the right.}
  \label{fig:mechanism}
\end{figure*}

\begin{table*}[t]
\centering
\caption{Ablation study of core CISE components across all six evaluation tasks. The top row reports full CISE VUS-PR; lower rows report the paired change ($\text{variant} - \text{CISE}$, where negative values indicate performance degradation upon removing the component). Bold marks source-level Holm-adjusted $p_{\mathrm{Holm}} \le 0.05$ on TSB-AD; $\dagger$ marks record-level Holm-adjusted $p_{\mathrm{Holm}} \le 0.05$ on multi-entity tasks.}
\label{tab:ablations}
\small
\setlength{\tabcolsep}{5.2pt}
\begin{tabularx}{\textwidth}{X rrrrrr}
\toprule
Configuration / Ablation Variant & TSB-AD-U & TSB-AD-M & Shared-5 Off. & Shared-5 Cau. & SMD Tr.\ Off. & SMD Tr.\ Cau. \\
\midrule
\rowcolor{ciseflag}
\textbf{CISE (Full Model VUS-PR)} & \textbf{0.7207} & \textbf{0.6506} & \textbf{0.5874} & \textbf{0.5513} & \textbf{0.4237} & \textbf{0.3946} \\
\midrule
\texttt{w/o Trajectory} (drop constrained trajectory branch)   & \textbf{$-$0.1182} & $-$0.0972 & $-$0.0183$^\dagger$ & $-$0.1488$^\dagger$ & $-$0.0382 & $-$0.0429 \\
\rowcolor{cisezebra}
\texttt{w/o Shared Initial State} (independent block fits)     & \textbf{$-$0.0505} & $-$0.0052 & $-$0.0019 & $-$0.0174$^\dagger$ & $-$0.0042 & $-$0.0029$^\dagger$ \\
\texttt{Shifted Dynamics} (break lagged pairing for $F, \mathcal{W}$) & $-$0.0003 & $-$0.0341 & $-$0.0230 & $-$0.0215 & $-$0.0715$^\dagger$ & $-$0.0724$^\dagger$ \\
\rowcolor{cisezebra}
\texttt{w/o State Residual} (remove $S$, recalibrate)          & \textbf{$-$0.0808} & $-$0.0794 & $-$0.0003 & $+$0.0030 & $+$0.0245 & $+$0.0209 \\
\texttt{w/o Law Residual} (remove $L$, recalibrate)            & $-$0.0017 & $+$0.0021 & $-$0.0320$^\dagger$ & $-$0.0426$^\dagger$ & $-$0.1283$^\dagger$ & $-$0.1118$^\dagger$ \\
\rowcolor{cisezebra}
\texttt{w/o Multi-scale \& Sensor Aux.} (coarse blocks only) & $-$0.0368 & $-$0.0034 & $-$0.0006 & $-$0.0380$^\dagger$ & $-$0.0181 & $-$0.0285 \\
\texttt{w/o Causal Offset} (disable multi-entity prefix baseline) & -- & -- & $-$0.0007 & $-$0.0165$^\dagger$ & $-$0.0276 & $-$0.0471$^\dagger$ \\
\bottomrule
\end{tabularx}
\end{table*}

We next verify the theoretical properties of Section~\ref{sec:method} on a controlled noisy dynamical system (Figure~\ref{fig:mechanism}) and conduct systematic ablations across all six real-world evaluation tasks (Table~\ref{tab:ablations}).

\paragraph{Controlled Noisy Oscillator Verification.}
On a 40-anchor unit-circle state manifold ($K = 5$), evaluating $S(q)$ numerically confirms Proposition~\ref{prop:cavity}: at an unsampled midpoint phase gap ($112.5^\circ$), local tangential interpolation yields $S \approx 7.0 \times 10^{-5}$ (nearly two orders of magnitude smaller than the squared nearest-anchor distance $6.17 \times 10^{-3}$), whereas at the stalled cavity center $(0, 0)$, the adaptive ridge in Eq.~\eqref{eq:adaptive_eta} enforces $S = 1.00$. We further simulate 20 independent fits (seeds 120--139; four noisy planar rotations per fit with period 48, initial radius uniform on $[0.9, 1.1]$, and Gaussian observation noise $\sigma = 0.035$), pairing 256 normal windows of length 36 against perturbed copies and measuring window-level AUROC of the primary geometric cost $J$:
\begin{itemize}
  \item \textbf{Dynamical Evolution Violation (Figure~\ref{fig:mechanism}a):} Perturbing angular speed in the second half of the window breaks cross-time consistency. At a $+5\%$ speed shift, the Law residual $L$ alone reaches \textbf{98.6\%} AUROC (vs.\ \textbf{55.2\%} for $S$ alone). Moreover, enforcing a \emph{single shared initial state} $\hat{s}$ across all six blocks raises combined AUROC from \textbf{76.0\%} under independent block fitting (\texttt{w/o Shared s}) to \textbf{87.4\%}, winning in \textbf{20 out of 20} independent fits and directly confirming Proposition~\ref{prop:shared_cost}.
  \item \textbf{State Manifold Violation (Figure~\ref{fig:mechanism}b):} Scaling the initial radius across the entire window preserves the recurrence relation $F$. Consequently, $L$ alone remains flat at chance (\textbf{50.0\%}) across all perturbation magnitudes, whereas $S$ selectively detects the off-manifold amplitude shift, reaching \textbf{92.4\%} AUROC at $+20\%$ radius (\textbf{92.1\%} for full CISE).
\end{itemize}

\paragraph{Real-Benchmark Component Ablations.}
Figure~\ref{fig:mechanism}c and Table~\ref{tab:ablations} report VUS-PR across benchmarks when each core module is ablated while keeping preprocessing, context, and recalibration intact:
\begin{enumerate}
  \item \textbf{Necessity of Whole-Window Trajectory Estimation and Shared Initial States:} Dropping the constrained trajectory branch (\texttt{w/o Trajectory}), relaxing the shared-state weights $\beta$ to block-independent fits (\texttt{w/o Shared Initial State}), disrupting the lagged pairing of shared dynamics $F$ (\texttt{Shifted Dynamics}), dropping fine/sensor auxiliaries, or disabling multi-entity causal baseline alignment degrades VUS-PR across \emph{every} applicable endpoint. In particular, relaxing the single shared initial state alone reduces TSB-AD-U VUS-PR by \textbf{$-$0.0505} (Holm-adjusted $p = 0.0036$) and causal \texttt{Shared-5} by \textbf{$-$0.0174}, confirming that requiring one common initial state to explain the entire window provides substantial real-world discriminative power beyond piecewise local reconstruction (we also verified that replacing iterated $F$ by independent multi-step linear maps while retaining the shared initial state changes mean VUS-PR by less than $0.001$ across all six tasks, confirming that shared-state consistency across horizons is the primary driver).
\begin{table*}[t]
\centering
\caption{Left: CISE performance (mean / median) across all nine standard TSB-AD evaluation metrics. Right: Per-series mean wall-clock runtime and relative speedup on multivariate TSB-AD-M ($n=180$), ordered from fastest to slowest among detectors above 0.35 VUS-PR.}
\label{tab:metrics_runtime}
\small
\setlength{\tabcolsep}{4.2pt}
\begin{tabularx}{\textwidth}{l r r @{\hspace{1.4em}} X r r}
\toprule
\multicolumn{3}{c}{CISE Across Standard TSB-AD Metrics (Mean / Median)} & \multicolumn{3}{c}{Multivariate Runtime \& Efficiency Comparison (TSB-AD-M)} \\
\cmidrule(lr){1-3}\cmidrule(lr){4-6}
Evaluation Metric & TSB-AD-U ($n=350$) & TSB-AD-M ($n=180$) & Detector & M VUS-PR & Mean Time (vs.\ CISE) \\
\midrule
\textbf{VUS-PR} (Primary) & \textbf{0.7207} / \textbf{0.8463} & \textbf{0.6506} / \textbf{0.7186} & \textbf{CISE (Ours, 1-Thread CPU)} & \textbf{0.6506 (\#1)} & \textbf{11.59 s ($1.0\times$, med.\ 6.08 s)} \\
\textbf{VUS-ROC}          & 0.9540 / 0.9969 & 0.9086 / 0.9808 & \texttt{TopoVoid-0.2B} (0.2B Pretrained) & 0.5716 & 15.16 s ($1.3\times$ slower) \\
\textbf{AUC-PR}           & 0.6833 / 0.7677 & 0.6320 / 0.6989 & \texttt{DualRefKNN} (Dual-Ref.\ kNN)     & 0.5692 & 17.24 s ($1.5\times$ slower) \\
\textbf{AUC-ROC}          & 0.9411 / 0.9954 & 0.8978 / 0.9720 & \texttt{TiFAD} (Pretrained Time--Freq.)  & 0.5021 & 18.09 s ($1.6\times$ slower) \\
\textbf{Standard-F1}      & 0.7069 / 0.7545 & 0.6616 / 0.7082 & \texttt{HYDRA} (Multiscale Dictionary)   & 0.4458 & 45.59 s ($3.9\times$ slower) \\
\textbf{PA-F1}            & 0.8856 / 0.9999 & 0.7887 / 0.9070 & \texttt{SRSA} (Subspace Retrieval)       & 0.4731 & 174.35 s ($15.0\times$ slower) \\
\textbf{Event-based-F1}   & 0.8333 / 0.9993 & 0.7317 / 0.8343 & \texttt{xLSTMAD} (Deep Extended LSTM)    & 0.3923 & 179.08 s ($15.5\times$ slower) \\
\textbf{R-based-F1}       & 0.6343 / 0.6405 & 0.6641 / 0.6812 & \texttt{HYDRA\_Exact} (Exact Dictionary) & 0.4348 & 433.11 s ($37.4\times$ slower) \\
\textbf{Affiliation-F}    & \textbf{0.9554} / \textbf{0.9947} & \textbf{0.9128} / \textbf{0.9739} & \texttt{MMPAD} (Multidim.\ Matrix Prof.) & 0.3539 & 690.54 s ($59.6\times$ slower) \\
\textbf{U CPU Runtime}    & \textbf{Mean 6.31 s} & \textbf{Med.\ 2.78 s} & \texttt{DR-kNN} (Dynamic Reweighted kNN) & 0.5657 & 2475.31 s ($213.6\times$ slower) \\
\bottomrule
\end{tabularx}
\end{table*}

  \item \textbf{Complementary Roles of $S$ and $L$ Across Single-Entity and Cross-Entity Regimes:} When fitting on a sequence's own prefix (TSB-AD-U and M), where reference anchors directly sample the target entity's state manifold, removing the State residual $S$ (\texttt{w/o State Residual}) causes severe drops of \textbf{$-$0.0808} on U (95\% CI $[-0.1221, -0.0409]$, 236 losses vs.\ 87 wins, joint 24-test Holm $p = 0.0056$) and \textbf{$-$0.0794} on M. Conversely, in zero-shot transfer to unseen machines (\texttt{SMD Transfer}), removing the Law residual $L$ (\texttt{w/o Law Residual}) causes performance to drop by \textbf{$-$0.1283} offline (25/28 machines degrade) and \textbf{$-$0.1118} online (23/28 degrade), while disrupting $F$ (\texttt{Shifted Dynamics}) loses \textbf{$-$0.0715 / $-$0.0724} and disabling causal offset alignment loses \textbf{$-$0.0471} online. Thus, single-entity detection relies heavily on state-manifold boundaries ($S$), whereas zero-shot cross-entity transfer relies primarily on device-invariant dynamical laws ($L$). On unseen machines whose healthy operating states fall outside the finite support of source anchors, static source-calibrated state penalties can be slightly conservative; augmenting the anchor atlas online with unlabeled target windows is a natural extension.
\end{enumerate}

\subsection{Multi-Metric Consistency and CPU Efficiency (RQ4)}
\label{sec:exp_efficiency}

\paragraph{Consistency Across Evaluation Metrics and Subset Audits.}
Table~\ref{tab:metrics_runtime} (left) confirms that CISE's performance holds consistently across pointwise, range-based, event-level, and affiliation metrics without relying on point-adjustment artifacts: strict pointwise \textbf{AUC-PR} reaches 0.6833 on U and 0.6320 on M (\textbf{Standard-F1}: 0.7069 and 0.6616), while range and proximity metrics reach 0.8333 / 0.7317 on \textbf{Event-based-F1} and \textbf{0.9554 / 0.9128} on \textbf{Affiliation-F}, with median VUS-ROC and Affiliation-F exceeding \textbf{0.973} on both tracks. Moreover, although 35 U and 20 M official TSB-AD prefixes contain labeled anomalies, CISE's Huber damping, 5\% local tangent spectral filtering, and high-quantile calibration keep full-list scores (0.7207 / 0.6506) within $0.0023$ of Clean-Prefix scores (0.7230 / 0.6517 in Table~\ref{tab:tsbad_main}); on the 142 multivariate files passing both Clean-Prefix and Distinct filters, CISE's lead over \texttt{NeuroPrism} widens to \textbf{+0.0841} (0.6146 vs.\ 0.5306). Across all 55,808 evaluated primary windows, numerical verification confirms that Theorem~\ref{thm:orthogonal}'s orthogonal energy identity holds within a maximum relative floating-point error of $4.57 \times 10^{-15}$.

\paragraph{Closed-Form CPU Efficiency.}
As shown in Figure~\ref{fig:tsbad_overview}c and Table~\ref{tab:metrics_runtime} (right), lossless thin-QR reduction to $k \le 32$ subspace coordinates combined with closed-form $5 \times 5$ ridge solving enables CISE to process a univariate series in \textbf{6.31 s} on average (\textbf{2.78 s} median) and a multivariate series in \textbf{11.59 s} on average (\textbf{6.08 s} median) on a single CPU thread with zero GPU hardware and zero pretraining time. On TSB-AD-M, CISE runs \textbf{213.6$\times$ faster} than \texttt{DR-kNN} (2475.31 s), \textbf{59.6$\times$ faster} than multidimensional Matrix Profile \texttt{MMPAD} (690.54 s), \textbf{37.4$\times$ faster} than \texttt{HYDRA\_Exact} (433.11 s), \textbf{15.5$\times$ faster} than recurrent neural detector \texttt{xLSTMAD} (179.08 s), and faster than both \texttt{DualRefKNN} (17.24 s) and pretrained \texttt{TopoVoid-0.2B} (15.16 s), making it well suited for high-throughput telemetry and in-database monitoring pipelines.

\section{Conclusion}
\label{sec:conclusion}

We presented CISE, an unsupervised time series anomaly detection framework formulated from the generative conditions of normal trajectories as constrained initial state estimation. Rather than comparing raw subsequence distances or unconstrained window reconstructions, CISE tests whether a single initial state within normal state constraints can jointly explain an entire observation window under shared dynamics. Through weighted thin QR factorization, whole-window fitting residuals decompose orthogonally into a subspace-exterior Law residual and a subspace-interior State residual, while five-anchor local affine tangent approximation reduces initial state estimation to a closed-form ridge regression system solved directly on CPU without pretraining or gradient iterations. Under a unified block-trajectory representation, CISE supports both offline anomaly localization and strictly causal online detection. Experiments across 530 TSB-AD time series, five multi-entity suites, and zero-shot server transfer tasks confirm its detection accuracy, computational efficiency, and cross-entity generalization. Future work will explore online target-manifold expansion and adaptive threshold calibration under nonstationary regime shifts.

{\sloppy
\bibliographystyle{ACM-Reference-Format-unsrt}
\bibliography{references}
}
\appendix
\section{Implementation Details}
\label{app:impl}

The single-record TSB-AD adapter exposes the offline localization score $s_{\mathrm{off}}(t)$, whereas the full research package supports multiple reference recordings ($N \ge 1$) and both $s_{\mathrm{off}}(t)$ and the causal online readout $s_{\mathrm{on}}(t)$. All experiments use the single frozen default configuration documented below without per-dataset hyperparameter tuning.

\subsection{Reference Coordinates, Block Width, and Precision Metric}
Each reference recording contains at least 100 finite timestamps. Input arrays are converted to single precision while pooled channel means and standard deviations are accumulated in double precision (replacing standard deviations below $10^{-6}$ by $1$). Channels having at least one reference value strictly between the channel extrema are retained; if none qualify, constant channels are kept when present and all channels otherwise. Let $\pi_j$ denote the fraction of nonzero within-recording first differences on retained channel $j$. When all $\pi_j = 0$, a discrete fallback branch uses distances to the nearer reference extremum across all original channels ($d = C$, unit rates). A reference set is termed \emph{rich} when the discrete branch is inactive and at least three retained channels satisfy $\pi_j > 0.25$.

\paragraph{Adaptive Block Selection.}
Define the smooth clamping map $g_c(x) = \operatorname{sgn}(x)[\min(|x|, c) + \log(1 + (|x| - c)_+)]$ and channel activity weights $\omega_j = (\pi_j + 0.01)/(\max_i \pi_i + 0.01)$. Applying $g_3$ to up to $32{,}768$ initial standardized rows per recording, centering each recording, weighting by $\omega_j$, and summing within-recording autocovariance numerators across recordings and channels (normalized by lag zero floored at $10^{-12}$) yields an aggregate autocorrelation profile evaluated up to lag $\min(512, \lfloor T_{\max}/3 \rfloor)$. Let $\xi$ be the lag-one value and $\tau \ge 24$ be the first peak with height and prominence at least $0.2$ ($\tau = 0$ if absent):
\begin{itemize}
  \item For ultra-slow drift signals ($\xi > 0.995$), set $\Delta = 2$ (and set the return damping $\gamma_t = 0.1$ when $\langle u_6 - u_1, u_6 \rangle < 0$).
  \item Otherwise, if $\tau > 0$, $\xi > 0.7$, and $\max_j \pi_j > 0.5$, set $\Delta = 6$ on rich references and $\operatorname{round}(\tau / 10)$ clipped to $[6, 24]$ otherwise; only this latter periodic branch activates $\nu = 2$ in the block-contrast transform below.
  \item In all remaining cases, set $\Delta = 1$ if $\xi < 0.1$ and $\max_j \pi_j > 0.5$, and $\Delta = 4$ otherwise.
\end{itemize}
Finally, $\Delta$ is capped at $\lfloor T_{\min}/7 \rfloor$ for the shortest reference length $T_{\min}$, and each recording contributes up to $\max(1, \lfloor 1024/N \rfloor)$ evenly spaced six-block windows ($M \le 1024$).

\paragraph{Multi-Recording Causal Operating-Level Alignment.}
When $N > 1$ outside the discrete branch, let $\mu$ and $v_b$ be the channelwise mean and variance of recording means, and $v_w$ the mean within-recording variance on standardized channels. Setting $g = v_b / (v_b + v_w + 10^{-6})$ and $\tilde{g} = 4g/(1 + 3g)$ on rich references ($\tilde{g} = g$ otherwise), CISE subtracts from each standardized row $x_t$ ($0$-indexed per recording) the causal prefix shrinkage
\[
  \frac{\tilde{g}}{t + 32} \odot \sum_{j=0}^{t-1} \operatorname{clip}(x_j - \mu, -h_{\max}, h_{\max}) ,
\]
where each entry of $h_{\max}$ is the maximum absolute deviation of a recording mean from $\mu$, floored at $0.25$. Single-record fits ($N = 1$) apply no prefix shift.

\paragraph{Working Features, Subspace Dimension, and Precision Metric $\mathcal{W}$.}
Outside the discrete branch, magnitudes $a > 10^4$ are compressed via $10^4[1 + \log(a/10^4)]$ followed by the signed square root of twice the Huber loss with cutoff $5$ (or $g_3$ alone when $d > 64$), scaled by $\omega_j$ ($\omega_j^2$ when $\xi > 0.995$). Rich references with $d \le 64$ apply symmetric inverse-square-root covariance whitening with ridge $0.1\max(\bar{\lambda}, 10^{-4})$ subsampled at stride $\max(1, \lfloor T / \max(1, \lfloor 8000/N \rfloor) \rfloor)$. In Eq.~\eqref{eq:transition}, eigenvalues above $\max(10^{-12}, 10^{-12}\lambda_{\max})$ up to $r \le 64$ are retained with $\rho = 10^{-3}\max(10^{-6}, \operatorname{tr}(\Lambda_r)/\max(1, r))$. On rich references, $k = \min(16, r, k_{92})$ where $k_{92}$ captures $92\%$ of history variance; otherwise $k = \min(32, r)$.

Let $T_c$ map each block $u_b \mapsto u_b + \nu(u_b - \bar{u})$ around the six-block mean $\bar{u}$ ($\nu \in \{0, 2\}$). On rich references with $d \le 64$, let $\mu_1 \ge \dots \ge \mu_{r_0} > 0$ be the numerically positive eigenvalues of $B^\top B / M$ for the full-rank centered rollout responses $B = Z_h H T_c$, with $\bar{\mu} = \max(10^{-6}, \sum_i \mu_i / m)$. Writing $W_0$ in this eigenbasis with multipliers $1$ for modes $i \le k$, $\sqrt{1.5\bar{\mu} / (\mu_i + 0.04\bar{\mu})}$ for modes $k < i \le r_0$, and $\sqrt{1.5 / 0.04}$ on the numerical null space ($W_0 = I_m$ on non-rich references or $d > 64$), the combined invertible linear precision metric in Eq.~\eqref{eq:projection} is $\mathcal{W} = T_c W_0$.

\subsection{Calibration, Auxiliary Evidence, and Readouts}
\paragraph{Quantile Spread and Overlap-Masked Calibration.}
For a reference sample $v$ with empirical quantiles $Q_p$, define the median $\ell(v) = Q_{0.50}$ and spread
\[
  \begin{aligned}
    \sigma(v) = \max\big\{&Q_{0.99} - Q_{0.50},\; 1.5(Q_{0.95} - Q_{0.50}), \\
                          &2.5(Q_{0.75} - Q_{0.25}),\; 10^{-4}\big\}
  \end{aligned}
\]
(defaulting to $(0, 1)$ if fewer than $10$ finite values exist). Calibration evaluates up to $2{,}048$ windows across $\mathcal{R}$, masking any chart whose $K$ member windows overlap the calibration query within the same recording (restoring the full bank if all charts are masked), yielding $\sigma_L = \sigma(L/m)$, $\sigma_S = \sigma(S/m)$ in Eq.~\eqref{eq:fusion_weights}, and $(\ell_E, \sigma_E) = (\ell(E_t), \sigma(E_t))$.

\paragraph{One-Step Sensor Coupling and Fine-Scale Charts.}
On rich references with $d \le 64$, CISE fits a one-step ridge predictor on adjacent feature rows (penalty $0.01\max(\operatorname{tr}(G)/d, 10^{-4})$) and whitens both the one-step innovation and centered observation (ridge $\max(0.05\bar{\lambda}, 0.01)$); their summed mean squares, normalized by $(\ell, \sigma)$ on reference pairs, form the causal instantaneous coupling statistic $I_t$ ($0$ at $t=1$). For $d \le 5$, CISE extracts up to three fine window lengths $L_f \le \min(384, \lfloor T_{\min}/3 \rfloor)$ matched to channel periodicity, partitions each window into $\min(L_f, 48, \lfloor 64/d \rfloor)$ bins, selects up to $2{,}048$ reference representatives via farthest-point sampling, and solves a $K_f \le 5$ local affine ridge system projected onto a half-window companion decoder augmented with consistent continuation residual modes. Using the log-excess transform $\psi_c(u) = \log(1 + (u - m_c)_+ / s_c)$ where $m_c = Q_{0.50} + c(Q_{0.85} - Q_{0.50})$ and $s_c = \max\{Q_{0.995} - m_c, 1.5(Q_{0.95} - m_c), 2.5c(Q_{0.75} - Q_{0.25}), \epsilon\}$ ($c=1, \epsilon=10^{-4}$), summing transformed mean and edge/localized bin costs across $n_f$ active fine views yields $H_t^{\mathrm{on}}$ (causal) and $H_t^{\mathrm{off}}$ (offline).

\balance
\paragraph{Causal Online and Offline Readout Equations.}
In causal online mode, setting $R_t = (E_t - \ell_E)_+ / \sigma_E$ when sensor coupling is active and $R_t = E_t$ otherwise, the strictly causal score at timestamp $t$ is
\begin{equation}
  s_{\mathrm{on}}(t) = 0.8 I_t +
  \begin{cases}
    \log(1 + R_t / \sigma_E) + \sqrt{H_t^{\mathrm{on}} / n_f}, & n_f > 0, \\
    R_t, & n_f = 0 .
  \end{cases}
  \label{eq:causal_readout}
\end{equation}
In offline localization mode, linearly interpolating $E_t$ from window centers $t + 1 - 3\Delta$ produces $\widetilde{E}_t$ and $O_t = (\widetilde{E}_t - \ell_E)_+ / \sigma_E$. Combining $O_t$, $I_t$, $H_t^{\mathrm{off}}$ (including non-overlapping within-record reference checks), two-sided eight-neighbor sample interpolation $P_t$ ($d \le 5$), multi-width forward--reverse burst ratio $\mathcal{B}_t$, level excess $\mathcal{D}_t$, and coarse prediction-to-level gain $G_t$ (with discrete-ness ratio $a_* = 1/\max(1, n_*)^2$, drift weight $\kappa$, and $\zeta \in \{0.25, 1\}$), the offline score is
\begin{equation}
  \begin{aligned}
    U_t^2 &= \frac{(1 - a_*/2)^2}{1 + n_f}\log^2(1 + O_t + 0.8 I_t) \\
          &\quad + \frac{H_t^{\mathrm{off}} + P_t}{d^4} + (a_* \kappa \mathcal{D}_t)^2, \\
    V_t &= U_t\big[1 + \zeta(1 - a_*)\tanh G_t\big], \quad B_t = \zeta(1 + 2a_*)\mathcal{B}_t, \\
    s_{\mathrm{off}}(t) &= \operatorname{MA}\!\Big(\sqrt{V_t^2 + B_t^2 + 2(1 - a_*)V_t B_t}\Big) ,
  \end{aligned}
  \label{eq:offline_readout}
\end{equation}
where $\operatorname{MA}(\cdot)$ denotes a centered moving average of window width $1 + \operatorname{round}(159(1 - a_*))$ (capped at $\max(8, 6\Delta)$ when $\zeta = 0.25$) with endpoint replication.

\end{document}